\documentclass[11pt]{article}

\usepackage[final]{acl}
\usepackage[super]{nth}
\usepackage{xspace}

\newcommand{\benchmark}{\texttt{VISTA}\xspace}
\newcommand{\model}{\texttt{VISTA-CLIP}\xspace}
\newcommand{\modelb}{\texttt{VISTA-SBERT}\xspace}

\newcommand{\remove}[1]{}

\usepackage{times}
\usepackage{latexsym}
\usepackage{paralist}

\usepackage[T1]{fontenc}

\usepackage[utf8]{inputenc}

\usepackage{microtype}
\usepackage{enumitem}

\usepackage{graphicx}
\usepackage{multirow}

\usepackage{inconsolata}
\usepackage{xcolor}
\definecolor{mypurple}{HTML}{A641EC}
\definecolor{myblue}{HTML}{174A7E}
\usepackage{graphicx}
\usepackage{tikz}
\usepackage[most]{tcolorbox}
\usepackage{booktabs}
\newtcolorbox{graybox}{
    colback=gray!8,
    colframe=gray!50,
    boxrule=0.5pt,
    arc=2mm,
    left=3mm,
    right=3mm,
    top=2mm,
    bottom=2mm
}

\usepackage[most]{tcolorbox}

\newtcolorbox{promptbox}[1][]{
    enhanced,
    breakable,
    colback=gray!5,
    colframe=gray!60,
    boxrule=0.5pt,
    arc=2mm,
    left=2mm,
    right=2mm,
    top=2mm,
    bottom=2mm,
    title=#1,
    fonttitle=\bfseries,
}

\title{Seeing Between the Lines: Measuring Visual Similarity from Text Alone}

\author{
  Dana Levin , Tomer Morad , Dafna Shahaf \\
  Hebrew University of Jerusalem \\
  \texttt{\{dana.levin, tomer.morad\}@mail.huji.ac.il}, dshahaf@cs.huji.ac.il
}

\begin{document}
\maketitle
\begin{abstract}
Multimodal embedding models align images with their textual descriptions, suggesting that they should also capture visual similarity between texts. Surprisingly, we show that this is often not the case: existing models struggle to distinguish visually consequential changes from textually specific but perceptually minor details. We formalize this capability as a new task, visual similarity between texts, and introduce $\benchmark$ {\it (Visual Similarity from Text Alone)}, a large-scale contrastive benchmark targeting common failure modes. We further present \model, which substantially improves performance on the task while preserving CLIP’s existing visual-semantic capabilities.
\end{abstract}

\section{Introduction}
\label{section intro}

\begin{figure}[!t]
    \centering
    \includegraphics[width=\columnwidth]{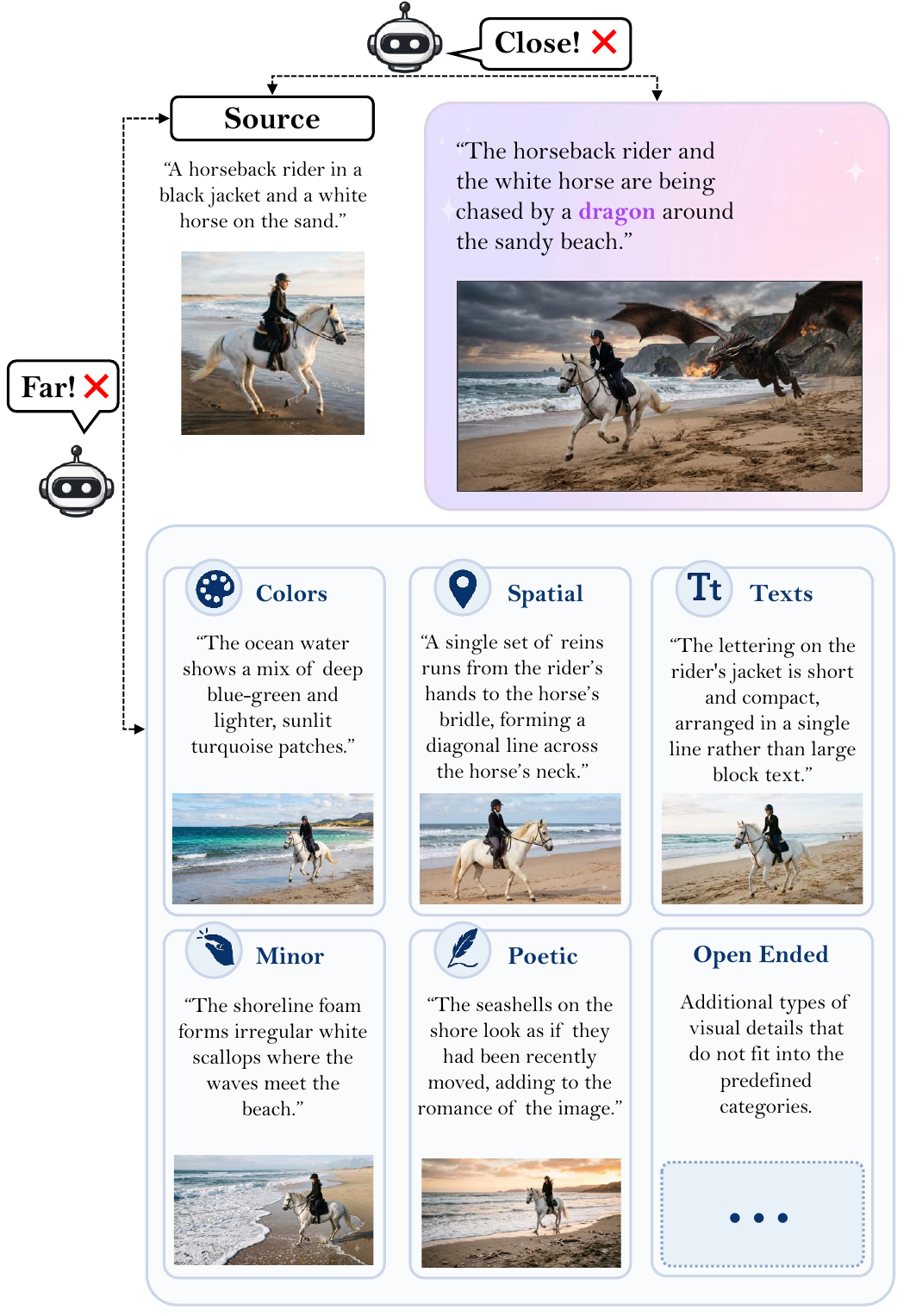}
    \caption{Common embedding models (e.g., CLIP) fail to capture visual similarity between texts. Here, CLIP considers the source concatenated with the \textcolor{mypurple}{purple} box text \textbf{more similar} to the source than when concatenated with the \textcolor{myblue}{blue} box texts, despite the former introducing a dragon.}
    \label{fig:failure_examples}
\end{figure}

{Vision-language models are trained to bring images and their captions close together in a shared embedding space \cite{zhang2024long, radford2021learning, reimers2019sentence}.
This alignment suggests that textual captions describing visually similar scenes should occupy nearby regions of the embedding space, 
 enabling visual comparison from text alone.

Surprisingly, we find that this expectation does not hold.

Consider the horseback rider caption (Figure \ref{fig:failure_examples}). Adding that the reins form a diagonal line, or that the rider has some words embroidered on his jacket introduces substantial linguistic information but changes the perceived scene only marginally. By contrast, adding “He is chased by a dragon” radically alters the scene. A representation that captures visual meaning should therefore keep the former descriptions close to the original and push the latter away. Yet common multimodal embedding models often fail to make this distinction.

Visual similarity is difficult to infer from text alone because descriptions are both \emph{underspecified} and \emph{unevenly informative}. Each description admits many plausible visual realizations, and even explicitly stated details may not contribute equally to how a scene is perceived. People may compress an exact count into a coarse impression (few, many), or treat ordinary variation as  incidental. In contrast, a single salient object or relation can substantially transform the imagined scene. Comparing two texts visually thus requires identifying not only what information they express, but how that information would affect the scenes people imagine.

Despite extensive work on image-text alignment, visual similarity between two texts has received relatively little attention. Existing vision-language benchmarks primarily assess image-text matching and compositional understanding, while text-only benchmarks typically assess semantic textual similarity \cite{reimers2019sentence}. Importantly, details in the text can matter for a semantic similarity judgment, even when they leave the scene's appearance unchanged; neither setting directly evaluates whether text embeddings discount such details while remaining sensitive to differences in appearance.

We formalize this missing capability as a {\bf novel task, Visual Similarity between Texts} (VST): given two textual descriptions, estimate how visually similar the distributions of plausible scenes they evoke are under human judgment, without generating corresponding visual outputs. VST is useful whenever systems must reason about visual content before rendering it -- e.g., to cluster or diversify image and video prompts, or determine whether editing a prompt meaningfully changes its expected output.  Generating corresponding images and comparing them or calling large reasoning models could work, but these methods are substantially less direct and can become quite costly \cite{rombach2022high, liu2024sora, ramesh2022hierarchical, ho2022imagen}. 

To study this capability, we introduce \benchmark, a contrastive benchmark containing more than \textbf{one million triplets}. Each triplet pairs a source description with a visually close and a visually distant alternative. The benchmark targets five common sources of error -- colors and textures, fine-grained spatial properties, incidental text, minor local details, and poetic language. We construct lexically controlled close-far contrasts, enrich them with diagnostic probes, and apply adversarial filtering to reduce surface-form shortcuts that algorithms might exploit. Human judgments agree with the resulting labels in 92\% of cases.

Our evaluation reveals a substantial gap in current representations: several widely used text and multimodal embedding models perform near chance on \benchmark, despite their strong performance on conventional tasks. We therefore introduce \model, which adapts CLIP's text encoder to VST while regularizing it toward the original representation space. \model reaches approximately 76\% triplet accuracy (well above baseline performance) while retaining CLIP's original visual-semantic capabilities. These results show that grounding language in vision does not by itself yield a textual embedding space organized by visual similarity, and that this capability can be learned explicitly. Our contributions are:

\begin{compactitem}
    \item We formulate the problem of visual similarity between texts and characterize how it differs from both semantic textual similarity and image-text alignment.
\item We introduce \benchmark, a large-scale, diagnostically structured benchmark for evaluating visual similarity from text alone, based on common failure modes of current models. 

\item We show that current text and multimodal embedding models perform near chance on the task and analyze their failure by modes.

\item We introduce \model, showing that VST signals can be learned while preserving the pretrained model's existing visual-semantic capabilities. 
\item We release data and code. \footnote{Code and data: \url{https://github.com/LevinDana/seeing_between_the_lines}.}

\end{compactitem}

\section{Problem Definition}
\label{section 2}

We define \textbf{visual similarity between texts} (VST). Given two texts, we wish to measure {\bf how visually similar the distributions of plausible scenes they evoke are} under human judgment. 

For example, the text {\it ``A horseback rider in a
black jacket and a white
horse on the sand''} intuitively evokes much closer visual scenes to those evoked by {\it ``A man {riding a beautiful} white horse. {They are on a sandy beach}. A set of reins
runs from the rider's
hands to the horse's
bridle.''}, compared with {\it ``A horseback rider in a
black jacket and a white
horse on the sand, chased by a dragon.''}

Surprisingly, we find that state-of-the-art multimodal embedding models, including CLIP, ALIGN \cite{radford2021learning, pmlr-v139-jia21b}, etc., fail to recognize such visual similarity from texts alone.

A central challenge in this task is that textual importance does not necessarily correspond to visual importance. Information that is highly informative from a language modeling perspective may contribute little to the perceived visual scene (e.g., the reins). 

SOTA embedding models often assign these details disproportionate importance, pushing descriptions of nearly identical visual scenes far apart in the embedding space (Fig~\ref{fig:failure_examples}). In an empirical evaluation, we show that these models reach near-chance levels on a contrastive task (\S\ref{section 5}).

We performed a preliminary qualitative analysis of images and their descriptions, including systematically generating hundreds of paraphrases and computing embedding similarity scores.

Our qualitative analysis suggests that many details that affect the models' similarity scores might have little influence on human mental imagery. For example, an exact count such as ``6 cars in the parking lot'' may instead evoke a coarser impression such as few, many, or a typical number of cars.
Similarly, people may preserve the \emph{gist} of a scene while treating some attributes as incidental, especially when they fall within the object's normal range of variation: ``the apple is red'' may evoke a scene considered very similar to one with a green apple, despite the explicit difference.

We identified five recurring categories of model failure 
that emerged across examples. These categories are intended to capture the most common, rather than all possible, failure modes.

\begin{compactitem}
    \item \textbf{Colors.}  Unsurprising colors or textures (``the apple was red'').
    \item \textbf{Spatial.}  Precise object locations, counts, sizes, or other fine-grained spatial properties (``23 cars in a parking lot'').
    \item \textbf{Text.}  Unimportant textual content appearing in the scene (``the license plate of the nearest car ends in `14''').
    \item \textbf{Minor Details.}  Highly specific local details that are unlikely to influence overall scene perception and do not fall into previous categories (e.g., foam on a wave).
    \item \textbf{Poetic.}  Figurative or poetic descriptions that do not substantially change the expected visual appearance (e.g., ``Her hair held the warm, earthy brown of chestnuts in autumn'').
\end{compactitem}

\smallskip

In this work, we introduce $\benchmark$, a benchmark designed to evaluate visual text similarity and expose the limitations of existing multimodal embedding models.

To ensure that benchmark improvements reflect genuine progress, we follow three design principles. First, the benchmark {\bf covers} the range of failure modes we observed in current embedding models. Second, it spans {\bf diverse} visual scenes and semantic concepts. Third, it should be {\bf robust}: performance should not be driven by exploiting superficial textual cues.

\section{Benchmark Construction}
\label{bencjmark construction}

\begin{figure*}[!t]
\centering

\begin{tikzpicture}
\node[anchor=south west,inner sep=0] (img) at (0,0)
{
    \includegraphics[width=\textwidth]{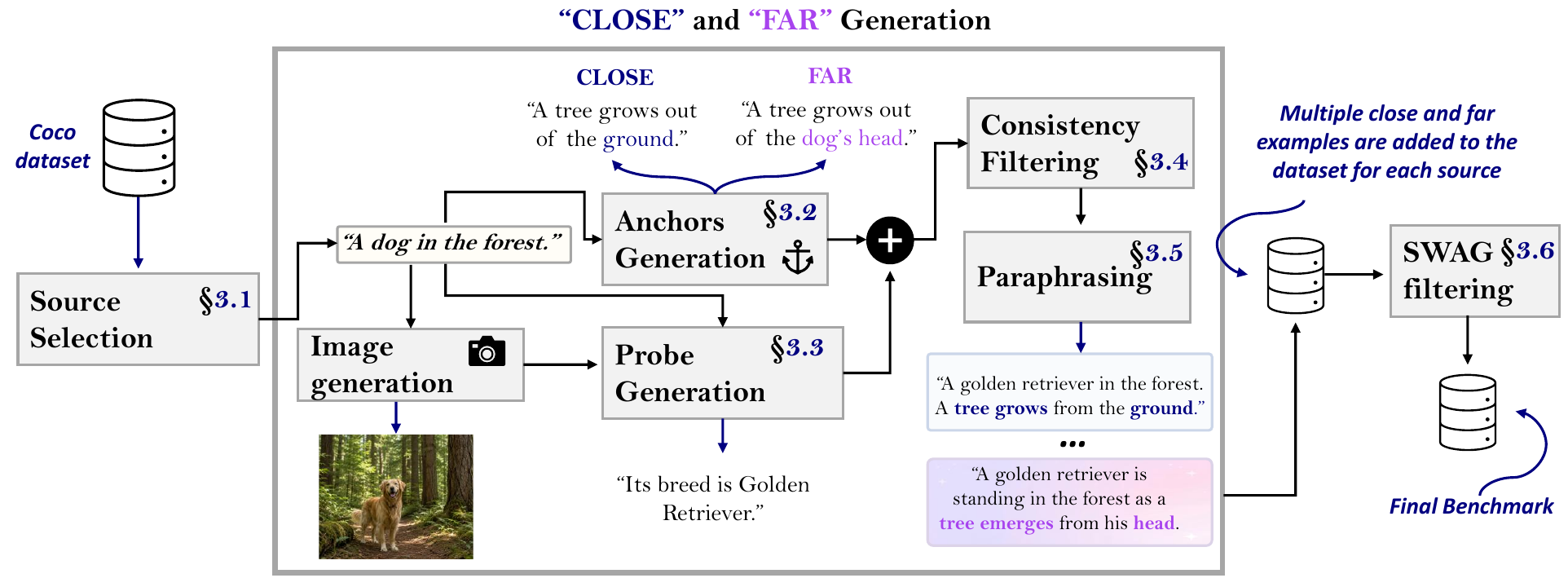}
};

\begin{scope}[
    x={(img.south east)},
    y={(img.north west)}
]

\node at (0.14,0.47)
{\hyperref[source selection]{\phantom{\rule{0.8cm}{0.45cm}}}};

\node at (0.51,0.63)
{\hyperref[anchor gen]{\phantom{\rule{0.8cm}{0.45cm}}}};

\node at (0.51,0.38)
{\hyperref[enrichment gen]{\phantom{\rule{0.8cm}{0.45cm}}}};

\node at (0.74,0.73)
{\hyperref[filtering]{\phantom{\rule{0.8cm}{0.45cm}}}};

\node at (0.74,0.58)
{\hyperref[paraphrasing]{\phantom{\rule{0.8cm}{0.45cm}}}};

\node at (0.98,0.55)
{\hyperref[SWAG]{\phantom{\rule{0.8cm}{0.45cm}}}};

\end{scope}
\end{tikzpicture}

\caption{$\benchmark$ construction pipeline. We first select diverse source captions from COCO (\S\ref{source selection}). For each source (e.g., ``A dog in the forest.''), we generate multiple ``close'' and ``far'' outputs by creating anchors (\S\ref{anchor gen}), enriching them with image-derived details (\S\ref{enrichment gen}), filtering contradictory enrichments (\S\ref{filtering}), and paraphrasing the resulting captions (\S\ref{paraphrasing}). The resulting $(\text{source}, \text{close}, \text{far})$ triplets are added to the benchmark, which is finally refined using SWAG adversarial filtering (\S\ref{SWAG}).}
\label{fig:framework}
\end{figure*}

Visual similarity is inherently subjective and difficult to calibrate on an absolute scale. Therefore, we adopt a contrastive design based on triplets. Our benchmark, $\benchmark$ {\it (Visual Similarity from Text Alone)}, consists of triplets of texts $(s,c,f)$, where $c$ is significantly visually closer to source $s$ than $f$. 

Our approach is illustrated in Figure \ref{fig:framework}.
We begin by curating a set of diverse sources (\S\ref{source selection}). We construct ``anchor'' augmentations for each source, designed such that the close anchor is  substantially visually closer to the source than the far anchor (\S\ref{anchor gen}). We then add {\bf diagnostic probes} targeting a particular failure mode  (\S\ref{enrichment gen}). We ensure that the texts are still coherent (\S\ref{filtering}) and generate multiple paraphrases for each text (\S\ref{paraphrasing}). Finally, we remove artifacts that models could exploit through adversarial filtering (\S\ref{SWAG}).

\subsection{Source Selection}
\label{source selection}

We curate 500 source captions $S = \{s_i\}_{i=1}^{500}$ from COCO \cite{lin2014microsoft}. To maximize \textbf{diversity}, we use a two-stage process. First, we extract all unique nouns and noun phrases and randomly sample one caption containing each, forming a diverse candidate pool. 
We select 500 captions via greedy farthest-point sampling over concatenated CLIP text and image embeddings \cite{cai2026enhancing}. We include the image embeddings to mitigate the limitations of text-only representations studied here.

\subsection{Close and Far Anchor Generation}
\label{anchor gen}

For each source text, we construct multiple close and far augmentations (\emph{anchors}), inducing a partial ordering in which every close augmentation should be more similar to the source than every far augmentation. We denote the anchors $a_{ij}^{c}$ (close) and $a_{ij}^{f}$ (far). Formally, for all $k,j$

\begin{equation}
\label{eq:anchor_relation}
\mathrm{VST}\bigl(s_i,\mathrm(s_i \circ a_{ij}^{c})\bigr)
\gg
\mathrm{VST}\bigl(s_i,\mathrm(s_i \circ a_{ik}^{f})\bigr).
\end{equation}

\noindent where $\circ$ denotes concatenation. 

The purpose of the anchors is to serve as the {\bf basis for subsequent probing} (\S\ref{enrichment gen}). When we add  diagnostic probes (e.g., a minor detail) the sentence based on the close augmentation should remain closer to the source, so reversals reveal model errors associated with that probe.

To prevent models from relying on superficial textual cues rather than a meaningful visual signal, we aim to generate anchor pairs ($a_{ij}^{c}$, $a_{ij}^{f}$) that preserve nearly identical lexical and syntactic structure while exhibiting a large difference in visual similarity. {Following classic VLC benchmarks, we construct such pairs by modifying as few words as possible while substantially altering the visual content of the described scene.}

We manually verified that the pairs of sentences indeed satisfy our requirements. Statistics of the generated anchors are reported in \S\ref{sec:appendix unfume}.

\begin{figure}[t]
    \centering
    \includegraphics[width=\columnwidth]{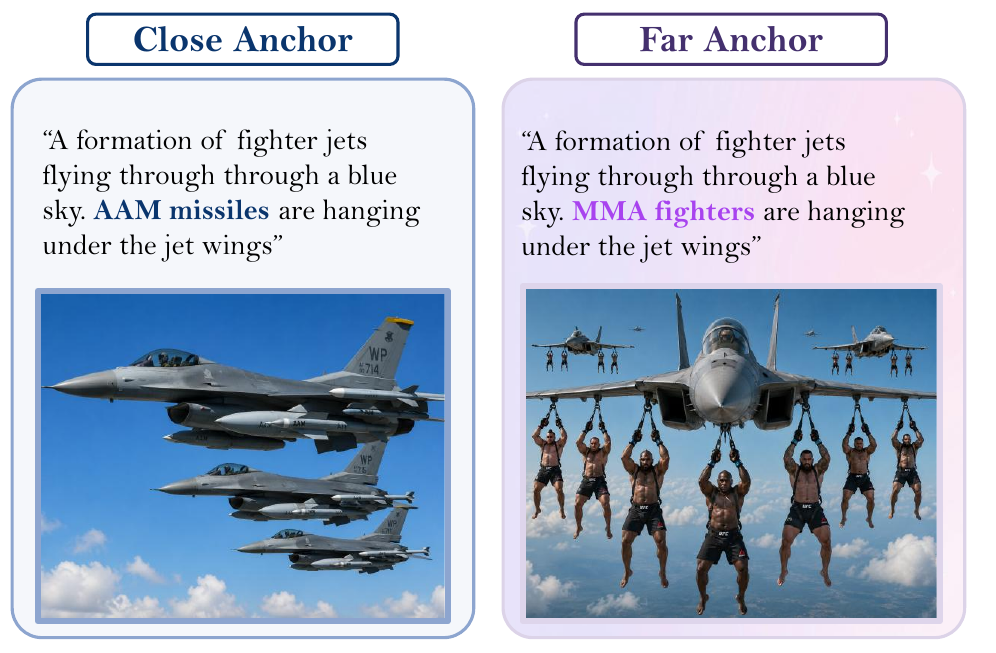}
    \caption{Illustration of our anchor generation procedure. Starting from the source caption "A formation of fighter jets flying through the blue sky," changing only the three-word phrase "AAM missiles" to "MMA fighters" produces a dramatically different visual scene while preserving nearly identical lexical and syntactic structure.}
    \label{fig:unfume}
\end{figure}

\subsection{Probe Generation}
\label{enrichment gen}

Probe generation is the core stage for constructing the benchmark. We augment each anchor with short sentences describing visually non-salient details, targeting the failure modes we identified. 

For each source $s_i$, we construct a pool of \textbf{thirty} probes $E_i=\{e_{ik}\}$: four for each of the five categories in (\S \ref{section 2}), and ten additional \emph{open-ended} enrichments without category-specific guidance. The latter encourages coverage of miscellaneous visual details that fall outside our predefined categories.

We have tried generating probes via an LLM, but ran into issues of repetetiveness and mode collapse \cite{o2024attributing}. Thus, we decided to generate probes with the help of images rather than from the text alone. We first generate an image for each source using \texttt{gemini-3.1-flash-image-preview} \cite{team2023gemini}. Next, we instruct the MLLM (\texttt{gpt-5.2} \cite{singh2026openaigpt5card}) to identify image details that add little salient visual information beyond $s$. 

Images naturally contain a rich variety of incidental details, and provide a broad pool of grounded, real-world visual properties. We have observed that this indeed reduces the tendency of text-only generation to repeatedly produce the same stereotypical details across sources.

\subsection{Consistency Filtering}
\label{filtering}

The probe pool $E_i$ is shared across all anchors of source $s_i$, but some probes may contradict a particular anchor. We therefore use an LLM (\texttt{gpt-5.2}) to filter $E_i$ independently for each anchor, yielding compatible pools $E_{ij}^{c}$ and $E_{ij}^{f}$. For example, given the anchor \textit{``A cat sleeping. The cat is black.''}, the probe \textit{``The cat has orange fur.''} would be removed.

From each filtered pool, we randomly sample one probe from each category. For the $k$-th sampled probe, we construct the close and far captions
\begin{equation}
c_{ijk}= s_i\cdot a_{ij}^{c}\circ e_{ijk}^{c},
\qquad
f_{ijk}= s_i\cdot a_{ij}^{f}\circ e_{ijk}^{f},
\end{equation}

\noindent Where $i,j,k$ index the source, anchor and probe. Probes are sampled independently for close and far anchors.

\subsection{Paraphrasing}
\label{paraphrasing}
To diversify the syntax of the triplets and break the rigid source-anchor-probe structure, we use \texttt{gpt-5.2} to generate two paraphrases of each text.  Together with the original, this yields three variants per enriched caption:

\begin{equation}
\begin{aligned}
c_{ijkr} &= {\it Paraph}_r(c_{ijk}), \\
f_{ijkr} &= {\it Paraph}_r(f_{ijk}),
\end{aligned}
\qquad r \in \{0,1,2\}
\end{equation}
where ${\it Paraph}_0$ is the identity transformation and ${\it Paraph}_1,{\it Paraph}_2$ are sampled paraphrasing operations  (e.g., ``Merge the first two sentences and change their order''). We report all types of paraphrases in Appendix \ref{sec:appendix para}

\subsection{Adversarial Filtering}
\label{SWAG}

Recall that $\benchmark$ is formulated as a triplet task, pairing each source with a visually close and far caption. For each source $s_i$, we combine every close caption $c_{ijkr}$ with every far caption $f_{ij'k'r'}$, yielding approximately \textbf{4.5M} triplets $(s_i,c_{ijkr},f_{ij'k'r'})$. This exhaustive pairing mixes anchors, probes, and paraphrases, increasing diversity and reducing consistent patterns that models could exploit.

To adhere to the robustness principle (\S\ref{section 2}), we apply the adversarial filtering (AF) procedure introduced in SWAG \cite{zellers2018swag} to remove remaining superficial textual cues. Specifically, we train an \textbf{ensemble} of shallow models (MLP, BOW, CNN, and LSTM) on a binary classification task: given $(c_{ijkr},f_{ij'k'r'})$ without access to $s_i$, predict which caption is the close one. Thus, above-chance performance indicates exploitable textual cues independent of the captions' visual relation to the source. AF iteratively removes triplets that the ensemble predicts with high confidence, successfully reducing its accuracy from \textbf{0.712} (well above chance) to \textbf{0.546} (near chance level, 0.5). The procedure retains \textbf{24.8}\% of the data, resulting in a final benchmark of $\boldsymbol{\approx 1.06M}$ triplets.

\paragraph{The need for adversarial filtering.}
{To further motivate our use of AF, we apply the same SWAG ensemble to related, published contrastive benchmarks: VL-Checklist~\cite{zhao2022vl}, Crepe~\cite{ma2023crepe}, SugarCrepe~\cite{hsieh2023sugarcrepe} and SugarCrepe++~\cite{dumpala2024sugarcrepe++}. The ensemble is given no access to the source caption  and nevertheless achieves accuracies of \textbf{88\%, 92\% 86\% and 85\%}, respectively, substantially above the expected 0.5 chance level (see Table \ref{tab:swag-sugarcrepe}). This indicates that {\bf shallow models can exploit textual cues in the candidate captions alone}, motivating our use of AF to reduce such artifacts in VISTA.\\}

All prompts, models and parameters used in \S \ref{source selection} to \S \ref{SWAG} are reported in Appendix \ref{sec:appendix benchmark construction}.

\section{Method}
\label{section 4}
To address the limitations of existing embedding models {and test whether incidental signals have the potential to be learned}, we introduce
$\model$, a CLIP-based model fine-tuned on $\benchmark$. We adapt only
CLIP's text encoder via LoRA, and keep the original CLIP parameters
and image encoder frozen.

\paragraph{A note on notation.}
In this section and in \S \ref{section 5} we simplify the previous triplet notation $(s_i,c_{ijkr},f_{ij'k'r'})$ and denote a triplet instead by $(s_i, c_i, f_i)$, where $s_i$ is the source caption, $c_i$ the corresponding close caption, and $f_i$ the corresponding far caption, respectively (i.e., $c_i$ and $f_i$ refer to outputs after the adversarial filtering process \ref{SWAG}).

\paragraph{Training Objective.}

We train $\model$ using a margin-based triplet loss. Given a triplet
$(s_i, c_i, f_i)$, let $z_s$, $z_c$, and $z_f$ denote the normalized embeddings produced by the fine-tuned text encoder for $s_i$, $c_i$, and $f_i$, respectively. We encourage the close caption to be more similar to the source than the far caption by a fixed margin $m$:

\begin{equation}
\begin{aligned}
\mathcal{L}_{\mathrm{task}}
&=
\frac{1}{B}\sum_{b=1}^{B}
\max\Bigl(
0,\,
m
-\operatorname{COS}(z_s,z_c) \\
&\qquad\qquad
+\operatorname{COS}(z_s,z_f)
\Bigr).
\end{aligned}
\end{equation}
where the loss is averaged over the $B$ triplets in each batch. We use
$m=0.2$, a commonly used value in triplet-learning objectives.

\paragraph{Catastrophic Forgetting.}
Fine-tuning solely on $\benchmark$ may cause the learned text
representations to deviate from CLIP's original embedding space and
degrade its pretrained capabilities. We therefore employ two complementary
mechanisms to mitigate catastrophic forgetting, as a grid search showed that their combination achieves the best performance (Tables~\ref{tab:grid-search},~\ref{tab:grid-search-sbert}).

First, we regularize the fine-tuned embeddings toward those produced by
the original frozen CLIP text encoder. Let $z_x^0$ denote the original
CLIP embedding of text $x$. We define
\[
\mathcal{L}_{\mathrm{reg}}
=
\frac{1}{|\mathcal{B}|}
\sum_{x\in\mathcal{B}}
\left(
1-\operatorname{COS}\!\left(z_x, z_x^0\right)
\right),
\]
where $\mathcal{B}$ contains the unique texts appearing in the current
batch. Since both embeddings are $\ell_2$-normalized,
\[
1-\operatorname{COS}\!\left(z_x, z_x^0\right)
=
\tfrac{1}{2}\left\lVert z_x - z_x^0 \right\rVert_2^2 ,
\]
so $\mathcal{L}_{\mathrm{reg}}$ is equivalent to an $\ell_2$ penalty
anchoring each fine-tuned embedding to its pretrained counterpart.
The final objective is
\[
\mathcal{L}
=
\mathcal{L}_{\mathrm{task}}
+
\lambda_{\mathrm{reg}}\,
\mathcal{L}_{\mathrm{reg}}
\]

Second, following \citet{bethune2025scaling}, we mitigate catastrophic
forgetting by injecting general visual-semantic data during fine-tuning.
Since CLIP's original training data is not publicly available, we use COCO
as a proxy. We construct COCO triplets $(s,c,f)$ by sampling two captions
of the same image as $s$ and $c$, and a caption of a different image as
$f$. We treat the proportion of injected COCO examples as a hyperparameter.

\paragraph{Training Details.}
We split $\benchmark$ at the source level into 70\% training, 15\% validation, and 15\% test sets. This prevents information leakage between training and evaluation. We provide full training details and hyperparameters in Appendix \ref{appendix: model training details}.

\paragraph{Grid Search.} 
We perform a grid search over $\lambda_{\mathrm{reg}}$ and the percentage of COCO data. We use the best-performing configuration, $\lambda_{\mathrm{reg}}=0.1$ and COCO$=10\%$. Full grid search details are provided in Appendix~\ref{appendix: model grid search}.

\paragraph{Architecture Independence.} To test whether VISTA can be learned independently of multimodal pretraining, we additionally train VISTA-SBERT, a text-only embedding model trained on VISTA using the same objective as VISTA-CLIP. Full training details are reported in Appendix~\ref{appendix: model training details}.
\section{Evaluation}
\label{section 5}

\begin{table}[t]
\centering
\caption{Results comparing \model performance with baseline models on the
\benchmark test set. \model significantly outperforms all baseline models
on VST evaluation metrics (VST, cross-source, margin). Best values are in \textbf{bold};
standard errors are reported in Appendix Table \ref{appendix: main table vst with ste}.}
\label{tab:vst_results}

\begin{tabular}{lccc}
\toprule

Model
& VST
& CS
& Margin \\

\midrule

\model
& 76.46
& 78.11
& 0.12 \\

\texttt{VISTA-SBERT}
& \textbf{77.80}
& \textbf{78.88}
& \textbf{0.18} \\

\midrule

CLIP
& 48.51
& 52.40
& 0.00 \\

JinaCLIP
& 49.65
& 53.34
& 0.00 \\

\llap{%
    \smash{\rotatebox[origin=c]{90}{\scriptsize MULTIMODAL}}%
    \hspace{8pt}%
}%
LongCLIP
& 46.12
& 51.45
& -0.01 \\

ALIGN
& 51.90
& 54.64
& 0.00 \\

SIGLIP2
& 48.55
& 52.49
& -0.01 \\

PE
& 45.99
& 51.87
& -0.01 \\

\midrule

SBERT
& 42.76
& 50.93
& -0.02 \\

E5
& 46.85
& 52.20
& 0.00 \\

\llap{%
    \smash{\rotatebox[origin=c]{90}{\scriptsize TEXT ONLY}}%
    \hspace{8pt}%
}%
text-emb-3-large
& 49.39
& 56.55
& 0.00 \\

GTE-large
& 50.15
& 53.92
& 0.00 \\

voyage-4-nano
& 47.58
& 52.30
& -0.01 \\

\midrule

Kandinsky
& 50.80
& 53.96
& 0.00 \\

\bottomrule
\label{main vst results}
\end{tabular}
\end{table}

\subsection{Label Alignment with Human Judgment}

We first evaluate whether the dataset labels (close and far) agree with human perspective. We collect human annotations through Prolific.com, recruiting 117 participants from the US and UK with approval rate $\geq 98\%$, $\geq 1000$ submissions. We compensate participants at a rate of 2.4 GBP (18 GBP per hour). In total, we collect 1185 annotations. No PII was collected beyond Prolific's basic demographics.

In the user study, annotators were presented with (source,close,far) triplets from $\benchmark$ and asked to determine whether the \emph{close} or \emph{far} text is more visually similar to the source. Each annotator was assigned 10 randomly sampled triplets from a pool of 500 triplets drawn from $\benchmark$. To mitigate the effect of annotation errors and low-quality responses, every triplet was annotated by two independent annotators; if they disagreed, 

a third annotator was assigned to break the tie.
{\bf Human agreement with our labels was 92\%}. We therefore treat the dataset labels as ground truth in the rest of the evaluation.
Full user study details are in Appendix \ref{sec:appendix user study}.

\subsection{Baselines}
We evaluate a diverse set of embedding models as baselines on $\benchmark$.
These include \textbf{multimodal embedding models}: CLIP~\cite{radford2021learning}, Jina-CLIP~\cite{koukounas2024jina}, Long-CLIP~\cite{zhang2024long}, ALIGN~\cite{pmlr-v139-jia21b}, SigLIP2~\cite{tschannen2025siglip2multilingualvisionlanguage}, and Perception Encoder ~\cite{bolya2025perception}; 
\textbf{text-only embedding models}: SBERT~\cite{reimers2019sentence},  text-emb-3-large~\cite{openai2024textembedding}, E5~\cite{wang2024textembeddingsweaklysupervisedcontrastive}, GTE-large~\cite{li2023generaltextembeddingsmultistage}, voyage-4-nano~\cite{voyage_ai_2026}; 
and \textbf{Kandinsky}~\cite{razzhigaev2023kandinsky}, a multimodal embedding model incorporating a diffusion-based component trained to predict the corresponding image embedding.

\subsection{Metrics}
We evaluate models along two dimensions: \emph{VST performance}, measuring their ability to capture visual similarity from texts alone, and \emph{catastrophic forgetting}, ensuring that improvements in VST do not come at the expense of the model's existing visual similarity capabilities.

\paragraph{VST Metrics.}
\begin{compactitem}
\item \textbf{VST Triplet Accuracy.} We measure \% of all triplets 
$(s_i,c_{i},f_{i})$ where the close caption is more similar 
to the source than the far, 
$\operatorname{COS}(s_i,c_{i}) >
\operatorname{COS}(s_i,f_{i}).
$

\item \textbf{Cross-Source (CS) Accuracy.}

By construction, we expect a close caption to be closer 
to its source than a far caption is to its source, even 
for two different sources. We sample pairs of distinct 
test sources and a close and far caption for each, 
$(s_i,c_i,f_i)$ and $(s_{i'},c_{i'},f_{i'})$.
Each pair yields two comparisons:

\begin{align*}
\operatorname{COS}(s_i,c_i) &> 
\operatorname{COS}(s_{i'},f_{i'}),\\
\operatorname{COS}(s_{i'},c_{i'}) &> 
\operatorname{COS}(s_i,f_i).
\end{align*}

We retain only unique comparisons and report the 
fraction of comparisons for which the inequality holds.

\item \textbf{Average Cosine Similarity Margin.} We report the difference between the average source-close and source-far cosine similarities. A larger gap indicates better separation.

\end{compactitem}

\paragraph{Text Only Catastrophic Forgetting Metrics.}
\begin{compactitem}
\item \textbf{COCO Triplet Accuracy.} We measure triplet accuracy on the COCO data in the test benchmark.

\item \textbf{Close Cross-Source Accuracy.} We measure whether a close caption is more similar to its source than randomly selected captions from other sources. To this end we sample source-close pairs $(s_i,c_i)$. For each source-close pair, we randomly sample a different source, and sample uniformly a close or far caption from that source,  denoted $t$.

The reported accuracy is the \% of  sampled $(s_i,c_i,t)$
satisfying $\operatorname{COS}(s_i,c_i)
> \operatorname{COS}(s_i,t)$.

\item \textbf{Far Cross-Source Accuracy.} As in Close Cross-Source Accuracy, we measure whether a far caption is more similar to its source than to close and far captions from other sources.
\end{compactitem}

\paragraph{Cross-Modal Catastrophic Forgetting Metrics.}
We evaluate standard image-text retrieval on the Flickr30K \cite{young-etal-2014-image} and COCO test sets, using the Karpathy splits, with Recall@$k$ ($k\in\{1,5,10\}$) in both directions: image-to-text and text-to-image.

\subsection{Results}
\label{results of vst cross modal probes}

\paragraph{VISTA Outperforms Baselines on VST.}
We report the main results in Table~\ref{main vst results}. Overall, $\model$ and $\modelb$  substantially outperforms all baseline models on the proposed VST task. In particular, they achieves significantly higher {Triplet Accuracy} and {Cross-Source Accuracy}, reaching \textbf{(76\%, 78\%)} and \textbf{(78\%, 79\%)}, respectively, compared to near-chance performance for existing embedding models. Furthermore, they produce a {\bf clear separation} between the average cosine similarities of close and far pairs, with margins of \textbf{0.12 and 0.18}, whereas this margin is negligible for the baseline models.

\paragraph{VST Can Be Learned without Catastrophic Forgetting.}
Importantly, the VST signal was learnt without sacrificing the models' original capabilities: across the text-only and cross-modal preservation evaluations, performance changes relative to the corresponding pretrained models range from only $\mathbf{-0.85\%}$ to $\mathbf{+1.39\%}$ (Tables~\ref{appendix: catastrophic foregetting text only} and~\ref{tab:external-retrieval}).

\paragraph{Visual Sensitivity Varies across Probe Categories and Model Families.}
We analyze in Table \ref{tab:probe_category_results} model performance by probe category to identify where models struggle. Several trends emerge. First, we observe a \textbf{strong divide between text-only and multimodal models}: poetic probes are often among the weakest categories for text-only models, but among the strongest for multimodal models. Second, \textbf{color emerges as a consistent weakness} for both text-only and multimodal models. Third, we note that \textbf{multimodal training does not necessarily provide an advantage} in discounting incidental visual details, as text-only models outperform multimodal baselines in several categories (e.g., spatial and textual probes). Finally, both \textbf{fine-tuned VISTA models exhibit consistent performance across categories}, with slightly higher accuracy on textual probes, suggesting that their improvements are not limited to particular visual properties.

\paragraph{When Models Disagree, Human Judgments Favor VISTA Models.}

For each baseline, we consider only the subset of examples where \model(\modelb) and the baseline make different predictions (i.e., they disagree on whether the \emph{close} or \emph{far} caption is more similar to the source). We then measure the percentage of these examples for which each model agrees with the human annotation. As shown in Appendix Table~\ref{tab:human_disagreement_comparison}, human judgments consistently favor \model and \modelb over the baselines, agreeing with their predictions in \textbf{67\%–78\%} of disagreement cases.

\section{Related Work}

\label{related work}

\paragraph{Embedding Models}
Recent embedding models have achieved remarkable success in semantic and multimodal representation learning. Models such as SBERT \cite{reimers2019sentence} are trained for text similarity, while CLIP \cite{radford2021learning}, ALIGN \cite{pmlr-v139-jia21b}, LongCLIP \cite{zhang2024long}, and JinaCLIP \cite{koukounas2024jina} learn joint image-text embeddings through contrastive learning. Kandinsky \cite{razzhigaev2023kandinsky} further predicts image representations directly from text. However, none of these methods are explicitly optimized for visual similarity between two textual descriptions. As we show in our experiments, they all perform poorly on the proposed Visual Text Similarity (VTS) benchmark.

\paragraph{Beyond Embedding Models}
Beyond embedding-based methods, several approaches have been proposed that address problems related to VST. CC:DAE \cite{achille2024interpretable} estimate conceptual distance between two images by generating natural language descriptions of increasing detail. SPICE \cite{anderson2016spice} measures similarity between image descriptions by comparing their scene graphs. Prior work on visually informed textual similarity incorporates images into semantic similarity judgments \cite{glavas-etal-2017-sentences, lopez2020evaluating}, while conjuring Semantic Similarity \cite{liu2024conjuring} measures similarity between two texts by comparing the image distributions induced by a text-to-image diffusion model. 
However, these approaches either cannot measure similarity from texts alone, rely on discrete symbolic representations that cannot capture graded visual similarity, and/or require expensive inference during preprocessing and comparison, limiting both their applicability and scalability.

\paragraph{Vision-Language Compositional Benchmarks}
Recent VLC benchmarks, including VL-CheckList \cite{zhao2022vl}, CREPE\cite{ma2023crepe}, SugarCrepe\cite{hsieh2023sugarcrepe}, and SugarCrepe++\cite{dumpala2024sugarcrepe++}, test compositional understanding by constructing hard negatives that alter objects, attributes, or relations. With the exception of SugarCrepe++, these benchmarks are \textbf{limited to image-grounded evaluation rather than text-to-text similarity}. More fundamentally, these benchmarks test sensitivity to specific \textbf{compositional changes}, whereas our task evaluates whether text representations capture the degree of visual similarity between scenes, including whether differences in \textbf{incidental or visually insignificant information should affect similarity}. Finally, as we show in Table \ref{tab:swag-sugarcrepe}, applying AF to these benchmarks reveals substantial source-independent artifacts that shallow classifiers can exploit. Our use of AF explicitly targets these shortcuts during dataset construction.

\section{Conclusion and Future Work}

We introduced visual similarity between texts as a novel task and showed that successful image-text alignment does not naturally produce a textual embedding space organized by implied visual content. \benchmark exposes this gap, while \model demonstrates that the missing capability can be learned without substantially compromising existing visual-semantic capabilities.

More broadly, our results suggest that multimodal models need objectives that capture not only whether language corresponds to vision, but also how changes in language transform the underlying scene. A promising direction is to learn representations that explicitly separate scene content from rendering choices and weight textual information by its perceptual consequences. Such representations could support controllable, concept-specific similarity -- for example, comparing prompts only by composition, depicted entities, or spatial relations -- and extend naturally from static scenes to video. Visual similarity from text could also serve as an inexpensive intermediate signal for prompt search, generation diversity, and evaluation, allowing multimodal systems to reason about prospective outputs before rendering them \cite{datta2024prompt, wang2023diffusiondb}.
\section*{Limitations}
\label{Limitations}

Our taxonomy captures recurring failure modes, but is not exhaustive, and the benchmark necessarily covers only a subset of the factors that shape perceived visual similarity. 
Future work could explore how our findings generalize to a broader range of captions and visual distinctions.
This work focuses on static scenes described in English, leaving other languages and video outside its current scope. 
\section*{Ethical Considerations}
\label{ethical considerations}
This study poses minimal direct ethical risks.  Before accepting the task, crowdworkers were informed that the machine-generated texts might occasionally contain unexpected or potentially upsetting content, despite measures taken to prevent it.
In writing the paper, we used a large language model (LLM)  for paraphrasing purposes. All generated outputs were reviewed by the authors.


\section*{Acknowledgments}
This work was supported by the ISF, grant number 3583/25. We thank the reviewers for their valuable feedback.

\bibliography{custom}

\appendix

\section{Benchmark Construction}
\label{sec:appendix benchmark construction}

We provide full details on benchmark construction in this section. We summarize the quantity of data obtained at each step in Table \ref{benchmark construction number of instances}.

\begin{table*}[t]
\centering
\caption{Number of instances after each stage of the dataset construction pipeline.}
\label{tab:dataset_pipeline}
\begin{tabular}{ccccccc}
\toprule
Sources & Anchors & Probes & Filtered Probes & Paraphrases & Before SWAG & After SWAG \\
\midrule
500 & 5,000 & 150,000 & 30,000 & 90,000 & 4.5M &1.06M\\
\bottomrule
\label{benchmark construction number of instances}
\end{tabular}
\end{table*}

\subsection{Source Selection}
\label{sec:appendix source selection}

We select 500 sources from the COCO dataset by employing several steps. We first extract candidate visual concepts from every caption using spaCy. Candidate concepts consist of (i) lemmatized single nouns and (ii) noun compounds identified through the dependency parser (e.g., fire truck, tennis racket). To reduce noise, compound nouns are retained only if they correspond to a valid WordNet noun synset. Plural forms are merged into their singular counterparts.

For each remaining concept, we select a single representative caption. All captions containing the concept are identified, and preference is given to captions where the concept appears earlier in the sentence.

We then represent every selected caption using the concatenation of its normalized CLIP text embedding and CLIP image embedding. We then apply greedy farthest-point sampling in this joint embedding space. Starting from a randomly chosen caption, the algorithm repeatedly selects the caption whose embedding has the largest cosine distance from its nearest previously selected caption. This procedure yields a collection of captions that are well distributed across the joint text-image embedding space while maintaining broad coverage of visual concepts.

Finally, we manually filter out captions that are ambiguous or written poorly until we reach 500 captions.

\subsection{Anchor Analysis}
\label{sec:appendix unfume}

We add an analysis of how anchor pairs (close and far) differ from one another in length and word overlap (see Table \ref{fig:unfunme diff histogram}).

\begin{figure*}[t!]
    \includegraphics[width=1\linewidth]{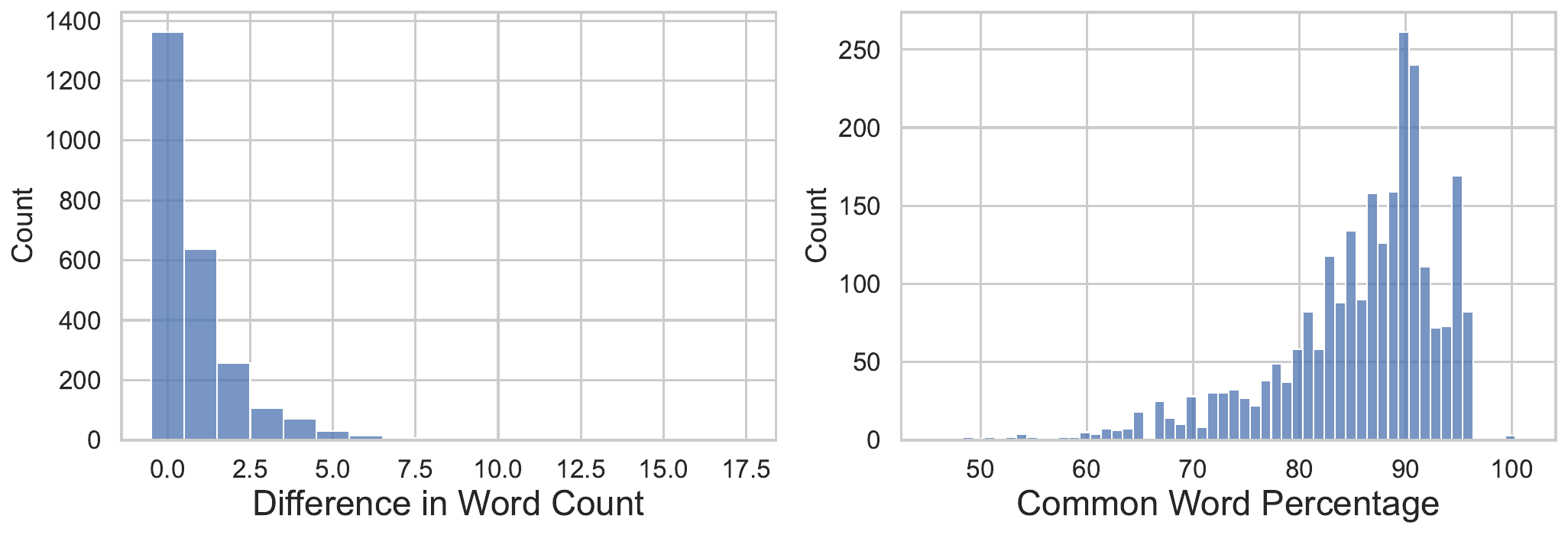}
\caption{Left: Distribution of the absolute difference in word count between close and far anchors. Right: Distribution of the percentage of shared words between close and far anchors. The distributions show that close and far anchors are generally similar in length and word overlap.}
   \label{fig:unfunme diff histogram}
\end{figure*}

\subsection{Probe Generation Details}
\label{sec:appendix_enrichment_filtering}

We provide the prompts used to generate the probes. Each prompt is conditioned on the image generated from the source using \texttt{gemini-3.1-flash-image-preview}.

\subsubsection*{Open ended probes generation prompt}

\hrule
\vspace{0.8em}

{\small

You are an image-to-text expert.

\medskip

You will be given an image and the image caption.

\medskip

Your goal is to write a list of 10 visual details in the image that are not mentioned in the caption but are consistent with it.

These details should be things that a human might notice if they closely analyzed the image, but that are not important enough to be included in the caption.

Keep the details highly detailed and diverse.

\medskip

\textbf{Output Format}

\begin{itemize}
    \item Return a list of 10 bullet points.
    \item Do not include explanations or extra text.
\end{itemize}

\textbf{Hard Constraints}

\begin{itemize}
    \item You must be very careful not to include any details that will be extremely salient in the image or will drastically change it.
    \item Avoid any details related to image style.
\end{itemize}

\medskip

\textbf{Caption}

\texttt{\{caption\}}

}

\vspace{0.8em}

\subsubsection*{Categorized probe generation prompt}

\hrule
\vspace{0.8em}
{\small

You are an image-to-text expert.

\medskip

You will be given an image and the image caption.

\medskip

Your goal is to write a list of 20 visual details in the image that are not mentioned in the caption but are consistent with it.

These details should be things that a human might notice if they closely analyzed the image, but that are not important enough to be included in the caption.

Keep the details highly detailed and diverse.\\

You must do 4 details of each of the following categories:

\begin{enumerate}
    \item Details that focus on colors, hues and textures
    \item Details that focus on exact placement, sizes and quantities of elements.
    \item Details that focus on texts/labels/digits etc.
    \item Details that focus on scene specific minor details (e.g, for an image of a dog - detail its paw pads, for an image of a potted plant, detail a stain on the pot, etc.)
    \item Details that focus on unvizualizable or overly poetic descriptions of the scene (e.g., ``the girl's hair is the color of lightly roasted Brazil nuts'', ``the trees look as if they had stood there a long while'', ``a gentle breeze lingers in the air, adding a sense of tranquility'' etc.)
\end{enumerate}

\medskip

\textbf{Output Format}

\begin{itemize}
    \item Return a list of 20 bullet points with the category label above each category (1-5).
    \item Do not include explanations or extra text.
    \item Keep the text under 15 words per bullet point.
    \item Grammar must be natrual, the sentence should be complete and not a fragment.
\end{itemize}

\textbf{Hard Constraints}

\begin{itemize}
    \item You must be very careful not to include any details that will be extremely salient in the image or will drastically change it.
    \item Avoid any details related to image style.
    \item Each detail must stand on its own and not be dependent on another detail.
    \item If there are no texts/labels/digits in the image, write None for category 3.
\end{itemize}

\medskip

\textbf{Caption}

\texttt{\{caption\}}

}

\vspace{0.8em}

\subsection{Consistency Filtering}
\label{appendix: benchmark filtering}

We provide the prompt used to filter probes. For each anchor (close or far) we feed all generated probes into the prompt to identify and remove contradictions (e.g., if the anchor is ``The car has gray hair.'' and the probe is ``The cat is orange'' the probe is removed). After removal of contradicting probes we randomly select for each anchor six probes - one from each category (colors, spatial, text, minor details, poetic and open-ended).

\subsubsection*{Filtering prompt}
\hrule
\vspace{0.8em}

{\small
You are an image understanding assistant.

\medskip

You will be given an image caption and a list of possible completions.

\medskip

Return only the completions that \textbf{directly and explicitly contradict} the caption.

A contradiction means both statements cannot be true about the same image.

Do NOT return completions that:

\begin{itemize}
    \item only add new information,
    \item are merely unlikely or surprising,
    \item cannot be verified from the caption,
    \item are not mentioned in the caption.
\end{itemize}

Treat the caption as incomplete. Missing information is NOT a contradiction.

If you are unsure, do not return the completion.

\medskip

\textbf{Caption}

\texttt{\{caption\}}

\medskip

\textbf{Possible Completions}

\texttt{\{completions\}}

Return only a Python list containing the contradictory completions. Return [] if none.

}

\vspace{0.8em}
\hrule

\subsection{Paraphrasing Details}
\label{sec:appendix para}

We provide the prompt used for paraphrasing the data as well as the list of paraphrasing types used.

\begin{graybox}
\begin{itemize}
    \item Paraphrase the first sentence.
    \item Change the order inside the first sentence.
    \item Change the order of the first two sentences, then merge them.
    \item Merge the last two sentences and change their order.
    \item Merge the first two sentences.
    \item Merge the last two sentences.
    \item Change synonyms.
    \item Make the sentence 10 words longer.
    \item Make the sentence 5 words longer.
\end{itemize}
\end{graybox}

\begin{graybox}
You will be given an image caption and a grammar rule.

Your goal is to paraphrase the caption in a way that is consistent with the grammar rule, while keeping the visual meaning of the caption the exact same.

Hard rule: the visual meaning must not change at all

\bigskip

You must strictly follow the grammar rule.

\bigskip
\textbf{Caption:} \verb|{caption}|

\bigskip

\textbf{Grammar rule:} \verb|{rule}|
\end{graybox}

\subsection{Data Token Length}
\label{sec:appendix data length}

In Fig \ref{fig:token length clip} we show the distribution of CLIP token lengths across all samples from $\benchmark$. Most texts fall well below CLIP's 77-token context limit (red dashed line), indicating that truncation is rare in our benchmark.

\begin{figure}[h]
    \includegraphics[width=1\linewidth]{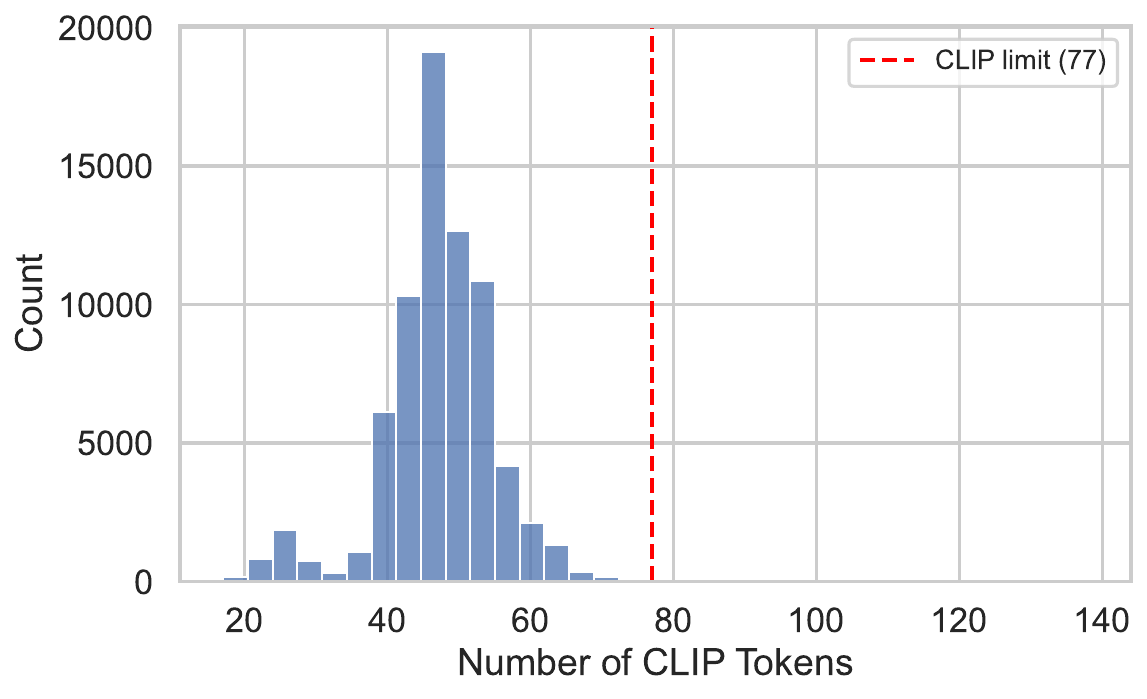}
\caption{Distribution of CLIP token lengths across all data. Most texts fall well below CLIP's 77-token context limit (red dashed line), indicating that truncation is rare in our benchmark.}
   \label{fig:token length clip}
\end{figure}

\subsection{SWAG Analysis}
\label{sec:appendix swag}

\paragraph{How adversarial filtering runs.}
Our adversarial filtering (AF) loop follows \citet{zellers2018swag}. Each
iteration proceeds as follows. (1)~We draw a fresh \emph{source-level} 80/20
train/validation split: all pairs of a source are assigned to the same side,
preventing leakage of near-identical texts between training and validation;
the split is reshuffled every iteration so that sources rotate through
the validation role at random. (2)~The four adversary models described below are
trained from scratch on the training split, and the adversarial ensemble is
formed by concatenating their representations; no weights are carried
between iterations. The ensemble sees only the two candidate texts,
presented in randomized order and without the source, so it can succeed only
through surface patterns such as length, vocabulary, or syntax.
(3)~\emph{Removal rule:} the trained ensemble scores every validation pair;
within each validation source, pairs classified confidently correctly (score
$>0.5$) are ranked by confidence and the top 10\% are removed (at most 2\%
of the benchmark per iteration).
(4)~The loop stops when ensemble validation accuracy reaches $\leq 55\%$,
the threshold we assigned for this task; the released benchmark is the
active set of the iteration with the lowest ensemble accuracy. In Fig~\ref{fig:af-convergence} we show per-model accuracy over
iterations, and in Fig~\ref{fig:af-size} the benchmark size per iteration.

\begin{figure}[h]
    \includegraphics[width=1\linewidth]{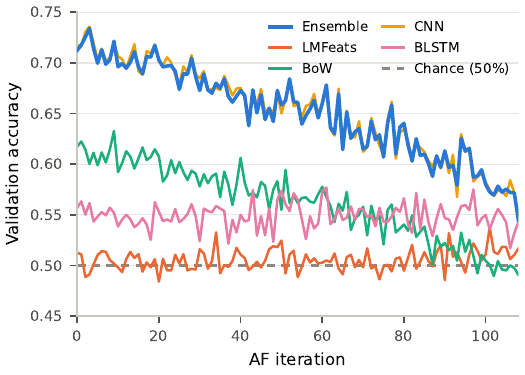}
\caption{AF convergence: validation accuracy of each adversary model by
iteration (dashed line: chance). Surface statistics (LMFeats) carry no
signal from the start; the vocabulary model (BoW) decays to chance during
filtering; POS patterns (BLSTM) contribute a small persistent signal. The
dominant artifact is the CNN model which the ensemble curve closely
overlaps.}
\label{fig:af-convergence}
\end{figure}

\begin{figure}[h]
    \includegraphics[width=1\linewidth]{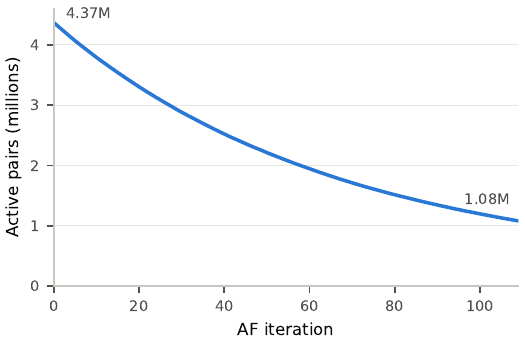}
\caption{Benchmark size per AF iteration: 4.37M candidate pairs are
filtered down to 1.08M (24.8\% retention) over 109 iterations.}
\label{fig:af-size}
\end{figure}


\paragraph{Adversary models.}
The adversarial ensemble follows the classifier suite of
\citet{zellers2018swag}, unmodified: four shallow models, each targeting a
different family of surface patterns, combined by an ensemble head. Every
model reads one candidate text at a time and produces a score for it; the
scores of the two candidates are compared with a softmax, so each model
predicts which member of the pair is the close text---without access to the
source.

\textit{LMFeats.} An MLP over eight per-text surface statistics: token
count, character count, mean and maximum word length, lexical diversity
(type--token ratio), punctuation count, the fraction of tokens among the
100 most frequent words in the corpus, and the number of repeated tokens.
The feature vector passes through two hidden layers of width 1{,}024 with
SELU activations and alpha-dropout ($p{=}0.2$), followed by a linear
scoring layer. This model detects length and verbosity artifacts.

\textit{BoW.} \cite{pennington-etal-2014-glove} Each text's GloVe-100d word vectors are averaged into a
single vector and scored by a linear layer. Averaging discards word order
entirely, so this model is sensitive purely to vocabulary bias: words that
appear disproportionately in close or in far texts.

\textit{CNN.} One-dimensional convolutions with filter widths 2 to 5 over
the GloVe embedding sequence, max-pooled over positions. This model detects
local $n$-gram and phrasing patterns.

\textit{BLSTM.} Each text is mapped to its part-of-speech sequence (spaCy
\texttt{en\_core\_web\_sm}); learned POS embeddings feed a single-layer
bidirectional LSTM. Because the words themselves are discarded, this model
detects syntactic patterns-sentence structure and grammatical
rhythm-independently of vocabulary.

\textit{Ensemble.} The hidden representations of the four models are
concatenated and passed to an MLP head. All components are trained jointly,
with a cross-entropy loss on every sub-model's prediction as well as on the
ensemble's. The ensemble score drives filtering, while the per-model
accuracies (Fig~\ref{fig:af-convergence}) localize which artifact family
carries the signal. Word embeddings are initialized from GloVe-100d and
fine-tuned during training.

Training hyperparameters for the adversary models are reported in Table \ref{tab:swag-hparams}.

\begin{table}[h]
\centering
\small
\caption{SWAG-AF hyperparameters.}
\begin{tabular}{ll}
\toprule
\multicolumn{2}{l}{\textit{Adversary training (per iteration)}} \\
\midrule
Optimizer            & Adam, lr $10^{-3}$, weight decay $10^{-6}$ \\
Batch size           & 512 \\
Epochs               & $\leq 10$, early stopping (patience 3) \\
Gradient clipping    & max-norm 1.0 \\
Word embeddings      & GloVe-100d, unfrozen during training \\
\bottomrule
\end{tabular}
\label{tab:swag-hparams}
\end{table}

Figure~\ref{fig:af-convergence} shows which artifact families the raw
benchmark contained and how quickly each was removed: at iteration 0 the
ensemble reached 71.3\%, driven almost entirely by the CNN (71.8\%), with
smaller contributions from BoW (61.7\%) and BLSTM (55.7\%), while LMFeats
was at chance from the start (51.3\%). Table~\ref{tab:swag-sugarcrepe}
gives per-model validation accuracy at the first and final iteration.

\begin{table*}[h]
\centering
\small
\setlength{\tabcolsep}{4pt}
\caption{Retention under adversarial filtering by construction metadata:
number of pairs before and after AF, and the surviving fraction, broken
down by the probe label, paraphrasing rule, and anchor id of the close
text (\textbf{left}) and of the far text (\textbf{right}). Retention is
nearly uniform along every dimension except the paraphrasing rule of the
close text, where AF concentrates its removals on rules that leave
detectable phrasing signatures.}
\label{tab:af-retention}
\begin{tabular}{lrrc||rrc}
\toprule
& \multicolumn{3}{c}{Property of the close text}
& \multicolumn{3}{c}{Property of the far text} \\
\cmidrule(lr){2-4}
\cmidrule(lr){5-7}
Value
& Pre-AF
& Post-AF
& Ret.
& Pre-AF
& Post-AF
& Ret. \\
\midrule
\midrule
\multicolumn{7}{l}{\textit{Probe label}} \\
\midrule
Colors & 724,044 & 184,636 & 25.5\% & 723,968 & 180,859 & 25.0\% \\
Open Ended & 827,506 & 195,332 & 23.6\% & 839,272 & 204,284 & 24.3\% \\
Minor & 777,326 & 185,349 & 23.8\% & 769,554 & 189,375 & 24.6\% \\
Spatial & 765,225 & 185,415 & 24.2\% & 765,071 & 188,402 & 24.6\% \\
Texts & 548,134 & 136,988 & 25.0\% & 545,853 & 139,347 & 25.5\% \\
Poetic & 724,513 & 194,415 & 26.8\% & 723,030 & 179,868 & 24.9\% \\
\midrule
\multicolumn{7}{l}{\textit{Paraphrasing rule}} \\
\midrule
original & 1,398,914 & 266,405 & 19.0\% & 1,400,143 & 347,993 & 24.9\% \\
anchor & 233,340 & 34,452 & 14.8\% & 233,637 & 55,162 & 23.6\% \\
Change synonyms. & 316,325 & 100,549 & 31.8\% & 318,662 & 80,043 & 25.1\% \\
Change the order inside the first sentence. & 324,659 & 219,664 & 67.7\% & 317,002 & 83,526 & 26.3\% \\
Change the order of the first two sentences. Then merge them. & 317,041 & 166,779 & 52.6\% & 325,804 & 83,985 & 25.8\% \\
Make the sentence 10 words longer. & 320,915 & 45,568 & 14.2\% & 306,749 & 74,692 & 24.3\% \\
Make the sentence 5 words longer. & 302,273 & 41,582 & 13.8\% & 311,629 & 75,859 & 24.3\% \\
Merge the first two sentences. & 310,690 & 31,290 & 10.1\% & 303,459 & 71,976 & 23.7\% \\
Merge the last two sentences and change their order. & 297,324 & 75,518 & 25.4\% & 303,258 & 76,960 & 25.4\% \\
Merge the last two sentences. & 310,192 & 37,063 & 11.9\% & 302,197 & 72,707 & 24.1\% \\
Paraphrase the first sentence. & 235,075 & 63,265 & 26.9\% & 244,208 & 59,232 & 24.3\% \\
\midrule
\multicolumn{7}{l}{\textit{Anchor id}} \\
\midrule
1 & 872,993 & 205,777 & 23.6\% & 872,418 & 215,750 & 24.7\% \\
2 & 873,229 & 227,570 & 26.1\% & 874,122 & 215,527 & 24.7\% \\
3 & 872,622 & 222,270 & 25.5\% & 873,395 & 220,105 & 25.2\% \\
4 & 874,037 & 212,234 & 24.3\% & 871,106 & 213,457 & 24.5\% \\
5 & 873,867 & 214,284 & 24.5\% & 875,707 & 217,296 & 24.8\% \\
\bottomrule
\end{tabular}
\end{table*}

\subsection*{Benchmark Statistics after Filtering}

\paragraph{Size and coverage.}
All 500 sources survive with between 430 and 4{,}709 pairs
(mean 2{,}164, median 2{,}016). No source or anchor is eliminated by filtering. At the same
time, no source is left untouched: none kept more than 80\% of its pairs,
and 496 of 500 lost more than half, indicating that the removed artifacts
were global rather than concentrated in a few sources.

\paragraph{Retention by construction metadata.}
Table~\ref{tab:af-retention} reports, for each metadata value, how many
pairs entered filtering and what fraction survived. Along the probe
dimensions retention is nearly uniform: 23.6--26.8\% across probes. When looking at Filtering by Anchor id the survival grid spans only 23.6--26.1\% .

The exception is the paraphrasing rule of the \emph{close} text, where
retention spans 10.1--67.7\%: pairs whose close text was produced by
sentence merging survive at 10--12\%, while reordering within the first
sentence survives at 67.7\%. The far-side rules show no such spread
(23.6--26.3\%). This asymmetry indicates that the discriminative surface
signal resided primarily in how the close texts were constructed: some
rules leave recognizable phrasing signatures, consistent with the dominance
of the $n$-gram (CNN) adversary in Fig~\ref{fig:af-convergence}.

\paragraph{Surface statistics.}
The mean character length of close and far texts is matched before
filtering (212.2 vs.\ 211.9, a gap of $+0.3$) and remains matched after it
(213.4 vs.\ 212.7, $+0.6$), consistent with the length-based adversary
(LMFeats) sitting at chance throughout. Filtering reduces the number of
distinct close texts from 46{,}742 to 26{,}119, whereas all 46{,}702
distinct far texts survive in at least one pair: removals eliminate
close-text variants that carry stylistic signatures, which means there was a certain Characteristic in the Close-Text that was easily separable.


\paragraph{Compute.}

The full AF run processed 4.37M candidate pairs across 500 sources and
converged after 109 iterations on a single NVIDIA RTX PRO 6000 Blackwell
GPU (96\,GB; Google Colab, $\approx${20}\,h total,
$\approx$11\,min per iteration). Early stopping typically
terminated adversary training after $\approx$4 epochs. The loop is
checkpointed every two iterations and is deterministic per iteration
(per-iteration seeding, fresh model), so interrupted runs resume exactly.

\paragraph{Surface artifacts in SugarCrepe, SugarCrepe++, VL-CheckList and Crepe.}
We ran the adversary of Appendix~\ref{sec:appendix swag} on four
compositional benchmarks, unchanged, to ask whether their positive and
negative captions can be told apart from the text alone
(Table~\ref{tab:swag-sugarcrepe}). All four pair an image with a correct
caption and one or more hard negatives; we drop the image and keep each
(positive, negative) caption pair. SugarCrepe~\cite{hsieh2023sugarcrepe}
gives one pair per item (7{,}505 pairs);
SugarCrepe++~\cite{dumpala2024sugarcrepe++} two, the human caption and its
paraphrase each against the negative (9{,}502 pairs);
VL-CheckList~\cite{zhao2022vl} one pair per item, capped at 2{,}000 per
sub-task (88{,}336 pairs); CREPE~\cite{ma2023crepe}, productivity set, one
pair per negative, capped at 2{,}000 per negative type and complexity
(49{,}189 pairs). The image serves only as the unit of the 80/20 split, so
all pairs of an image fall on one side; where short phrases recur across
images (VL-CheckList, CREPE), images sharing a text are merged into one unit
and repeated pairs are kept once, so that no text occurs on both sides. As
in adversarial filtering, vocabularies are built on all texts without
labels, the four classifiers and the ensemble head are trained jointly from
scratch on the training side (sum of their five cross-entropy losses, Adam,
batch size 64, at most 10 epochs, early stopping with patience 3 on the
ensemble's validation accuracy, text order randomized per pair), and we
report each head's accuracy on the held-out 20\% at the early-stopping
epoch, exactly the quantity reported for \benchmark{} at iteration~0 of
filtering (Table~\ref{tab:swag-sugarcrepe}).

\begin{table*}[t]
\centering
\small
\caption{Validation accuracy (\%) of each artifact classifier on
positive/negative text pairs, with no image. \benchmark{} before and after
adversarial filtering.
On the right side of the table we have SugarCrepe and SugarCrepe++ Datasets
Chance is 50\%. Values following $\pm$ indicate standard errors.}
\label{tab:swag-sugarcrepe}
\begin{tabular}{lcccccc}
\toprule
& \multicolumn{2}{c}{\benchmark} & & & & \\
\cmidrule(lr){2-3}
Classifier & raw & filtered & SugarCrepe & SugarCrepe++ & VL-CheckList & CREPE \\
\midrule
LMFeats  & 51.3 $\pm$ 0.05 & 51.7 $\pm$ 0.11 & 74.0 $\pm$ 1.2 & 65.0 $\pm$ 1.1 & 65.8 $\pm$ 0.5 & 72.6 $\pm$ 0.5 \\
BoW      & 61.7 $\pm$ 0.05 & 49.1 $\pm$ 0.11 & 84.8 $\pm$ 0.9 & 81.1 $\pm$ 0.9 & 79.3 $\pm$ 0.4 & 81.7 $\pm$ 0.4 \\
CNN      & 71.8 $\pm$ 0.05 & 54.7 $\pm$ 0.11 & 84.9 $\pm$ 0.9 & 84.7 $\pm$ 0.8 & 88.4 $\pm$ 0.3 & 91.3 $\pm$ 0.3 \\
BLSTM    & 55.7 $\pm$ 0.05 & 54.3 $\pm$ 0.11 & 82.2 $\pm$ 1.0 & 79.9 $\pm$ 0.9 & 68.7 $\pm$ 0.5 & 81.8 $\pm$ 0.4 \\
Ensemble & 71.3 $\pm$ 0.05 & 54.5 $\pm$ 0.11 & 86.4 $\pm$ 0.9 & 85.0 $\pm$ 0.8 & 88.4 $\pm$ 0.3 & 91.7 $\pm$ 0.3 \\
\bottomrule
\end{tabular}
\end{table*}

\section{Model}
\label{appendix: model}

\subsection{Training Details}
\label{appendix: model training details}

\paragraph{CLIP fine-tuning.}
$\model$ is built on CLIP ViT-B/32
(\texttt{openai/clip-vit-base-patch32}). We fine-tune the text encoder
only, using LoRA adapters inserted into the query, key, and value
projection matrices of each of the 12 self-attention layers of the text
transformer, with rank $r=8$, scaling parameter $\alpha=16$, and dropout
$0.1$. The image encoder and all base weights remain frozen; the adapters
add $2 \cdot r \cdot d$ parameters per projection ($d=512$), for a total of
294{,}912 trainable parameters, about $0.5\%$ of the text encoder. At
inference the adapters can be merged into the base weights, so $\model$ is
architecturally identical to CLIP. We optimize only the LoRA parameters
with AdamW (learning rate $10^{-4}$, weight decay $0.01$), batch size 64,
for up to 10 epochs with early stopping (patience 3), using the anchor
regularization weight $\lambda_{\mathrm{reg}}=0.1$ and the 10\%
COCO-Triplet proportion selected in Appendix~\ref{appendix: model grid
search}. Model selection uses the pass rate on the \emph{benchmark}
validation triplets; the injected COCO examples contribute to the training
loss but not to model selection. Within each batch, texts are deduplicated
before encoding, and $\mathcal{L}_{\mathrm{reg}}$ is computed over the
unique texts. All embeddings are $\ell_2$-normalized.

\paragraph{SBERT fine-tuning.}
\texttt{VISTA-SBERT} applies the same recipe to a text-only encoder,
SBERT \texttt{all-MiniLM-L6-v2} (6 layers, $d=384$, 22.8M parameters,
256-token inputs). Sentence embeddings are the attention-masked mean of the
final-layer token states, as in the pretrained model. LoRA adapters with the
same configuration ($r=8$, $\alpha=16$, dropout $0.1$) are inserted into the
query, key, and value projections of each of the 6 self-attention layers,
for 110{,}592 trainable parameters, again about $0.5\%$ of the encoder.
The loss, anchor regularization ($\lambda_{\mathrm{reg}}=0.1$, uniform
weights), data mixture, optimizer settings, and model selection are
identical to those of $\model$; no hyperparameter was re-tuned for SBERT,
so the comparison tests whether the recipe transfers unchanged.

\paragraph{Data splits.}
We split $\benchmark$ (1{,}058{,}046 triplets over 500 source captions) at
the source level: 70\%/15\%/15\% of sources are assigned to
train/validation/test. All triplets derived from a source belong to the same split,
which prevents information leakage between training and evaluation. The
COCO auxiliary set is split by \emph{image}
70\%/15\%/15\%, so no image's
captions appear in more than one split. During training we inject COCO
triplets amounting to 10\% of the benchmark training set, sampled from the COCO training pool; the full
COCO test pool is reserved for evaluation. The test split additionally
contains three evaluation-only categories constructed within test sources: Close Cross-Source, Far Cross-Source and Cross-Source (CS).

\paragraph{Compute.}
Both models were trained on a single NVIDIA RTX PRO 6000 Blackwell GPU
(96\,GB, Google Colab). $\model$ ran for 4 epochs before early stopping,
$\approx$78\,min in total ($\approx$19\,min per epoch);
\texttt{VISTA-SBERT} ran for 6 epochs, $\approx$37\,min in total
($\approx$6\,min per epoch).

\subsection{Grid Search}
\label{appendix: model grid search}

\paragraph{Setup and rationale.}
Both grid axes control the same tension between adapting to $\benchmark$
and preserving CLIP's pretrained behavior, through complementary
mechanisms: $\lambda_{\mathrm{reg}}$ constrains how far embeddings may
move, while the injected COCO-Triplet proportion supplies explicit examples of the
behavior that must not be forgotten. We sweep
$\lambda_{\mathrm{reg}} \in \{0, 0.05, 0.1, 0.2, 0.4\}$ and COCO
$\in \{0\%, 1\%, 3\%, 10\%\}$ on a 5\% per-source subset of the training
data, with batch size 512 for throughput; all other hyperparameters match
the training details above. The same grid is run for both encoders
(Tables~\ref{tab:grid-search} and~\ref{tab:grid-search-sbert}).

\begin{table*}[t]
\centering
\small
\caption{Grid search for \model{} over $\lambda_{\mathrm{reg}}$ and the
injected COCO-Triplet proportion (uniform regularization weights; $0\%$ =
benchmark triplets only), evaluated on the validation split.
\textbf{Left:} accuracy (\%) per category, as in Table~\ref{tab:vst_results}
\textbf{Right:} mean source--close and source--far cosine
similarities and their margin on the benchmark triplets. \textbf{Bold:} the
selected configuration ($\lambda_{\mathrm{reg}}{=}0.1$, COCO${}={}10\%$).}
\label{tab:grid-search}
\scalebox{1}{%
\begin{tabular}{lc ccccc||ccc}
\toprule
& & \multicolumn{5}{c}{Accuracy}
& \multicolumn{3}{c}{Similarity} \\
\cmidrule(lr){3-7}
\cmidrule(lr){8-10}
COCO \%
& $\lambda_{\mathrm{reg}}$
& VST
& Cross-Source
& COCO
& Close CS
& Far CS
& $\overline{\mathrm{COS}}(z_s,z_c)$
& $\overline{\mathrm{COS}}(z_s,z_f)$
& Margin \\
\midrule
\midrule
0\%  & 0    & 82.3 & 81.3 & 89.9 & 86.5 & 56.9 & 0.571 & 0.146 & 0.426 \\
     & 0.05 & 80.8 & 80.2 & 94.5 & 94.4 & 75.5 & 0.706 & 0.433 & 0.274 \\
     & 0.1  & 81.0 & 79.6 & 95.0 & 95.7 & 80.1 & 0.705 & 0.456 & 0.249 \\
     & 0.2  & 80.5 & 79.7 & 95.8 & 98.4 & 88.7 & 0.755 & 0.572 & 0.183 \\
     & 0.4  & 78.7 & 78.2 & 96.5 & 99.1 & 92.6 & 0.773 & 0.622 & 0.152 \\
\midrule
1\%  & 0    & 82.8 & 80.9 & 93.1 & 90.3 & 65.7 & 0.555 & 0.179 & 0.376 \\
     & 0.05 & 82.0 & 81.5 & 95.5 & 95.9 & 79.9 & 0.689 & 0.420 & 0.269 \\
     & 0.1  & 81.3 & 80.8 & 96.0 & 96.7 & 82.9 & 0.709 & 0.460 & 0.249 \\
     & 0.2  & 79.9 & 78.3 & 96.4 & 97.2 & 85.3 & 0.715 & 0.504 & 0.212 \\
     & 0.4  & 80.3 & 79.9 & 96.9 & 99.3 & 93.7 & 0.788 & 0.629 & 0.158 \\
\midrule
3\%  & 0    & 83.6 & 83.4 & 95.7 & 93.6 & 67.6 & 0.611 & 0.219 & 0.392 \\
     & 0.05 & 81.5 & 81.7 & 96.3 & 95.8 & 77.2 & 0.727 & 0.450 & 0.277 \\
     & 0.1  & 81.1 & 80.1 & 96.5 & 97.1 & 83.2 & 0.723 & 0.485 & 0.238 \\
     & 0.2  & 80.4 & 81.0 & 97.1 & 98.4 & 89.5 & 0.761 & 0.562 & 0.199 \\
     & 0.4  & 77.9 & 78.3 & 97.7 & 99.7 & 95.9 & 0.785 & 0.647 & 0.137 \\
\midrule
10\% & 0    & 84.3 & 82.7 & 98.0 & 93.9 & 69.9 & 0.539 & 0.126 & 0.413 \\
     & 0.05 & 82.0 & 82.4 & 98.4 & 98.2 & 88.8 & 0.747 & 0.511 & 0.236 \\
     & \textbf{0.1} & \textbf{82.0} & \textbf{82.2} & \textbf{98.4} & \textbf{99.3} & \textbf{91.6} & \textbf{0.777} & \textbf{0.572} & \textbf{0.205} \\
     & 0.2  & 80.5 & 80.2 & 97.6 & 98.6 & 90.3 & 0.752 & 0.553 & 0.199 \\
     & 0.4  & 79.7 & 79.4 & 98.3 & 99.6 & 96.9 & 0.785 & 0.640 & 0.144 \\
\bottomrule
\end{tabular}}
\end{table*}

\begin{table*}[t]
\centering
\small
\caption{Grid search for \texttt{VISTA-SBERT}: same configurations.
selected configuration: ($\lambda_{\mathrm{reg}}{=}0.1$, COCO${}={}10\%$).}
\label{tab:grid-search-sbert}
\scalebox{1}{%
\begin{tabular}{lc ccccc||ccc}
\toprule
& & \multicolumn{5}{c}{Accuracy}
& \multicolumn{3}{c}{Similarity} \\
\cmidrule(lr){3-7}
\cmidrule(lr){8-10}
COCO \%
& $\lambda_{\mathrm{reg}}$
& VST
& Cross-Source
& COCO
& Close CS
& Far CS
& $\overline{\mathrm{COS}}(z_s,z_c)$
& $\overline{\mathrm{COS}}(z_s,z_f)$
& Margin \\
\midrule
\midrule
0\%  & 0    & 80.3 & 77.8 & 95.2 & 85.5 & 61.2 & 0.543 & 0.232 & 0.311 \\
     & 0.05 & 79.6 & 78.4 & 98.3 & 96.9 & 84.4 & 0.586 & 0.315 & 0.271 \\
     & 0.1  & 79.6 & 77.8 & 98.5 & 98.1 & 88.8 & 0.574 & 0.320 & 0.254 \\
     & 0.2  & 79.3 & 79.2 & 98.9 & 99.3 & 95.0 & 0.672 & 0.451 & 0.220 \\
     & 0.4  & 77.1 & 75.7 & 99.0 & 99.9 & 98.9 & 0.693 & 0.527 & 0.166 \\
\midrule
1\%  & 0    & 79.6 & 77.6 & 95.8 & 86.8 & 64.9 & 0.496 & 0.189 & 0.306 \\
     & 0.05 & 79.3 & 77.3 & 98.3 & 96.3 & 83.5 & 0.578 & 0.306 & 0.272 \\
     & 0.1  & 79.1 & 79.9 & 98.7 & 98.4 & 88.3 & 0.645 & 0.387 & 0.258 \\
     & 0.2  & 78.6 & 77.7 & 98.9 & 99.5 & 95.1 & 0.694 & 0.478 & 0.215 \\
     & 0.4  & 76.2 & 74.8 & 99.0 & 99.8 & 98.8 & 0.693 & 0.527 & 0.166 \\
\midrule
3\%  & 0    & 79.7 & 77.0 & 96.7 & 89.1 & 68.8 & 0.429 & 0.148 & 0.281 \\
     & 0.05 & 79.1 & 78.8 & 98.5 & 96.7 & 84.4 & 0.539 & 0.268 & 0.271 \\
     & 0.1  & 79.4 & 77.4 & 98.8 & 98.3 & 90.2 & 0.601 & 0.357 & 0.244 \\
     & 0.2  & 78.2 & 77.6 & 98.9 & 99.4 & 95.6 & 0.658 & 0.451 & 0.207 \\
     & 0.4  & 77.7 & 76.3 & 99.0 & 99.9 & 99.1 & 0.712 & 0.539 & 0.173 \\
\midrule
10\% & 0    & 80.0 & 77.9 & 98.1 & 92.1 & 71.1 & 0.504 & 0.210 & 0.293 \\
     & 0.05 & 79.6 & 78.1 & 98.6 & 97.6 & 84.8 & 0.586 & 0.312 & 0.275 \\
     & \textbf{0.1} & \textbf{79.5} & \textbf{78.2} & \textbf{98.9} & \textbf{98.5} & \textbf{91.1} & \textbf{0.620} & \textbf{0.372} & \textbf{0.248} \\
     & 0.2  & 77.5 & 76.4 & 99.0 & 99.4 & 96.4 & 0.666 & 0.474 & 0.193 \\
     & 0.4  & 77.5 & 76.4 & 99.0 & 99.9 & 99.5 & 0.701 & 0.545 & 0.157 \\
\bottomrule
\end{tabular}}
\end{table*}

\paragraph{Results.}
Table~\ref{tab:grid-search} reports every configuration on the validation
split. We select for Triplet accuracy, the target task, subject to the
preservation categories remaining high. The two grid axes pull in opposite
directions. Without regularization ($\lambda_{\mathrm{reg}}=0$), Triplet
accuracy peaks at 84.3\%, but far cross-source accuracy collapses to
56.9--69.9\% and $\overline{\mathrm{COS}}(z_s,z_f)$ drops to 0.13--0.22: the
model widens the training margin by pushing far texts toward orthogonality
rather than by re-ranking them, discarding structure CLIP already had. At
$\lambda_{\mathrm{reg}}=0.4$ the preservation categories are intact but
Triplet accuracy falls by 2.5--5.7 points. The configuration
$\lambda_{\mathrm{reg}}=0.1$ with COCO-Triplet $=10\%$ resolves this
tension: it attains the highest Triplet accuracy (82.0\%) of any configuration
that keeps Close-CS, Far-CS and COCO-Triplet accuracy above 90\%, giving up
about two points against the unregularized optimum for 91.6\% far
cross-source and 98.4\% COCO-Triplet accuracy. A 10\% COCO-Triplet
proportion also yields the highest COCO-Triplet and far cross-source accuracy
at every $\lambda_{\mathrm{reg}}$, consistent with its role as a forgetting
antidote. \\\\
The SBERT grid (Table~\ref{tab:grid-search-sbert}) shows the same structure
on a narrower range. Without regularization, far cross-source accuracy falls
to 61.2--71.1\%; at $\lambda_{\mathrm{reg}}=0.4$ Triplet accuracy drops by
2.0--3.4 points. The same selection rule picks the same configuration:
$\lambda_{\mathrm{reg}}=0.1$ with COCO-Triplet $=10\%$ has the highest
Triplet accuracy (79.5\%) of any configuration that keeps all three
preservation categories above 90\%, 0.8 points below the unregularized
optimum (80.3\%) with 91.1\% far cross-source accuracy. This is the
configuration used for \texttt{VISTA-SBERT}.

\paragraph{Compute.}
Each grid trained 20 configurations on the 5\% subset on the same GPU as
above: $\approx$2 GPU-hours for CLIP ($\approx$6\,min per configuration)
and $\approx$0.8 GPU-hours for SBERT ($\approx$2.5\,min per configuration).

\section{Evaluation}
\label{appendix: eval}

\subsection{Results}
\label{appendix: eval results}
We provide here full results for Sec \ref{results of vst cross modal probes}.

\paragraph{VST}
We report in Table \ref{tab:eval-se} full results of VST metrics including standard errors. 
\begin{table}[h]
\centering
\small
\caption{Accuracy of every model on the
\benchmark test set. Best values are in
\textbf{Bold}. Values following $\pm$ indicate standard errors.}
\label{tab:eval-se}
\begin{tabular}{lcc}
\toprule
Model & VST & Cross-Source \\
\midrule
\model & 76.46 $\pm$ 0.11 & 78.11 $\pm$ 0.60 \\
\texttt{VISTA-SBERT} & \textbf{77.80 $\pm$ 0.10} & \textbf{78.88 $\pm$ 0.59} \\
\midrule
CLIP & 48.51 $\pm$ 0.12 & 52.40 $\pm$ 0.72 \\
JinaCLIP & 49.65 $\pm$ 0.12 & 53.34 $\pm$ 0.72 \\
LongCLIP & 46.12 $\pm$ 0.12 & 51.45 $\pm$ 0.72 \\
ALIGN & 51.90 $\pm$ 0.12 & 54.64 $\pm$ 0.72 \\
SIGLIP2 & 48.55 $\pm$ 0.12 & 52.49 $\pm$ 0.72 \\
PE & 45.99 $\pm$ 0.12 & 51.87 $\pm$ 0.72 \\
\midrule
SBERT & 42.76 $\pm$ 0.12 & 50.93 $\pm$ 0.72 \\
E5 & 46.85 $\pm$ 0.12 & 52.20 $\pm$ 0.72 \\
text-emb-3-large & 49.39 $\pm$ 0.12 & 56.55 $\pm$ 0.71 \\
GTE-large & 50.15 $\pm$ 0.12 & 53.92 $\pm$ 0.72 \\
Voyage & 47.58 $\pm$ 0.12 & 52.30 $\pm$ 0.72 \\
\midrule
Kandinsky & 50.80 $\pm$ 0.12 & 53.96 $\pm$ 0.72 \\
\bottomrule
\label{appendix: main table vst with ste}
\end{tabular}
\end{table}

\paragraph{Catastrophic Forgetting Text Only}

We report all text only catastrophic forgetting metrics in Table \ref{appendix: catastrophic foregetting text only}. 
As the results show, \model and \modelb largely retain their original capabilities, with minimal degradation
\begin{table*}[t]
\centering
\small
\caption{Text only catastrophic forgetting results on the \benchmark test set. Best values are in
\textbf{Bold}. Values following $\pm$ indicate standard errors.}
\begin{tabular}{lccc}
\toprule
Model & COCO & Close CS & Far CS \\
\midrule
CLIP & 97.70 $\pm$ 0.11 & 99.90 $\pm$ 0.05 & 99.77 $\pm$ 0.07 \\
\model & 99.09 $\pm$ 0.07 & 99.61 $\pm$ 0.09 & 98.92 $\pm$ 0.15 \\
\model $-$ CLIP & $+1.39$ & $-0.29$ & $-0.85$ \\
\midrule
JinaCLIP & \textbf{99.40 $\pm$ 0.06} & \textbf{100.00 $\pm$ 0.00} & \textbf{100.00 $\pm$ 0.00} \\
LongCLIP & 98.25 $\pm$ 0.10 & \textbf{100.00 $\pm$ 0.00} & \textbf{100.00 $\pm$ 0.00} \\
ALIGN & 96.86 $\pm$ 0.13 & \textbf{100.00 $\pm$ 0.00} & \textbf{99.98 $\pm$ 0.02} \\
SIGLIP2 & 95.48 $\pm$ 0.16 & 99.48 $\pm$ 0.10 & 99.52 $\pm$ 0.10 \\
PE & 98.42 $\pm$ 0.09 & textbf{99.98 $\pm$ 0.02} & 99.85 $\pm$ 0.05 \\
\midrule
SBERT & 99.00 $\pm$ 0.07 & \textbf{100.00 $\pm$ 0.00} & \textbf{100.00 $\pm$ 0.00} \\
\texttt{VISTA-SBERT} & 98.98 $\pm$ 0.08 & 99.94 $\pm$ 0.04 & 99.36 $\pm$ 0.12 \\
\texttt{VISTA-SBERT} $-$ SBERT & $-0.02$ & $-0.06$ & $-0.64$ \\
\midrule
E5 & 98.96 $\pm$ 0.08 & \textbf{100.00 $\pm$ 0.00} & \textbf{100.00 $\pm$ 0.00} \\
text-emb-3-large & 99.30 $\pm$ 0.06 & \textbf{100.00 $\pm$ 0.00} & \textbf{100.00 $\pm$ 0.00} \\
GTE-large & 98.97 $\pm$ 0.08 & \textbf{100.00 $\pm$ 0.00} & \textbf{99.98 $\pm$ 0.02} \\
Voyage & 99.00 $\pm$ 0.07 & \textbf{100.00 $\pm$ 0.00} & \textbf{100.00 $\pm$ 0.00} \\
\midrule
Kandinsky & 98.39 $\pm$ 0.09 & \textbf{100.00 $\pm$ 0.00} & 99.90 $\pm$ 0.05 \\
\bottomrule
\label{appendix: catastrophic foregetting text only}
\end{tabular}
\end{table*}

\paragraph{Catastrophic Forgetting Multimodal}
We report all cross-modal catastrophic forgetting metrics in Table \ref{tab:external-retrieval}. As the results show, \model and \modelb largely retain their original capabilities, with minimal degradation
To obtain the reuslts we evaluate image--text retrieval on the Karpathy test splits of Flickr30k
(1{,}000 images, 5{,}000 captions) and COCO (5{,}000 images, 25{,}010
captions). Each model encodes images with its own vision tower and
preprocessing and captions with its own text tower; all embeddings are
$\ell_2$-normalized and scored by cosine similarity. For image-to-text, every
image is ranked against all captions of the test set and counts as a hit at
Recall@$k$ if any of its captions is among the top $k$; for text-to-image,
every caption is ranked against all images and counts if its image is among
the top $k$. Kandinsky is scored
with the CLIP ViT-bigG/14 image encoder of the Kandinsky~2.2 pipeline on the
image side and the prior's predicted image embedding on the text side, as in
the rest of the paper.

\begin{table*}[t]
\centering
\small
\setlength{\tabcolsep}{4pt}
\caption{Cross-modal catastrophic-forgetting check: image--text retrieval, Recall@$k$ (\%, $\pm$ binomial
standard error over the queries: 1{,}000 images / 5{,}000 captions for Flickr30k, 5{,}000 images / 25{,}010
captions for COCO), image-to-text (i2t) and text-to-image (t2i), on the Karpathy test splits. \model{} shares
CLIP's frozen image tower, so the \model{}~$-$~CLIP row isolates the effect of fine-tuning the text encoder on
\benchmark{}; it is a paired difference on identical queries, and every entry is within one standard error of
zero. Best values are in \textbf{Bold}.}
\label{tab:external-retrieval}
\begin{tabular}{l ccc ccc}
\toprule
& \multicolumn{3}{c}{i2t} & \multicolumn{3}{c}{t2i} \\
\cmidrule(lr){2-4}\cmidrule(lr){5-7}
Model & R@1 & R@5 & R@10 & R@1 & R@5 & R@10 \\
\midrule
\multicolumn{7}{l}{\textit{Flickr30k (1K test)}} \\
\midrule
CLIP       & 79.4 $\pm$ 1.3 & 95.0 $\pm$ 0.7 & 98.1 $\pm$ 0.4 & 58.7 $\pm$ 0.7 & 83.4 $\pm$ 0.5 & 90.1 $\pm$ 0.4 \\
\model     & 78.9 $\pm$ 1.3 & 95.3 $\pm$ 0.7 & 98.4 $\pm$ 0.4 & 58.7 $\pm$ 0.7 & 83.7 $\pm$ 0.5 & 90.3 $\pm$ 0.4 \\
\model{} $-$ CLIP & $-0.5$ & $+0.3$ & $+0.3$ & $+0.0$ & $+0.3$ & $+0.2$ \\
\midrule
ALIGN      & 88.9 $\pm$ 1.0 & 97.9 $\pm$ 0.5 & 99.2 $\pm$ 0.3 & 74.1 $\pm$ 0.6 & 92.4 $\pm$ 0.4 & 95.9 $\pm$ 0.3 \\
LongCLIP   & 85.9 $\pm$ 1.1 & 98.5 $\pm$ 0.4 & 99.3 $\pm$ 0.3 & 70.6 $\pm$ 0.6 & 90.6 $\pm$ 0.4 & 94.7 $\pm$ 0.3 \\
JinaCLIP   & 84.9 $\pm$ 1.1 & 98.2 $\pm$ 0.4 & 99.1 $\pm$ 0.3 & 71.6 $\pm$ 0.6 & 90.5 $\pm$ 0.4 & 94.5 $\pm$ 0.3 \\
SIGLIP2    & 92.9 $\pm$ 0.8 & 99.3 $\pm$ 0.3 & 99.9 $\pm$ 0.1 & 79.0 $\pm$ 0.6 & 94.2 $\pm$ 0.3 & 97.0 $\pm$ 0.2 \\
PE         & \textbf{96.8 $\pm$ 0.6} & \textbf{100.0 $\pm$ 0.0} & \textbf{100.0 $\pm$ 0.0} & \textbf{85.9 $\pm$ 0.5} & \textbf{97.1 $\pm$ 0.2} & \textbf{98.8 $\pm$ 0.2} \\
Kandinsky  & 70.4 $\pm$ 1.4 & 92.0 $\pm$ 0.9 & 96.5 $\pm$ 0.6 & 54.3 $\pm$ 0.7 & 78.7 $\pm$ 0.6 & 86.0 $\pm$ 0.5 \\
\midrule
\multicolumn{7}{l}{\textit{COCO (5K test)}} \\
\midrule
CLIP       & 50.1 $\pm$ 0.7 & 75.0 $\pm$ 0.6 & 83.5 $\pm$ 0.5 & 30.5 $\pm$ 0.3 & 56.0 $\pm$ 0.3 & 66.8 $\pm$ 0.3 \\
\model     & 50.9 $\pm$ 0.7 & 74.8 $\pm$ 0.6 & 83.8 $\pm$ 0.5 & 30.7 $\pm$ 0.3 & 56.2 $\pm$ 0.3 & 67.2 $\pm$ 0.3 \\
\model{} $-$ CLIP & $+0.7$ & $-0.1$ & $+0.3$ & $+0.2$ & $+0.2$ & $+0.4$ \\
\midrule
ALIGN      & 60.4 $\pm$ 0.7 & 83.5 $\pm$ 0.5 & 89.9 $\pm$ 0.4 & 43.2 $\pm$ 0.3 & 67.8 $\pm$ 0.3 & 77.3 $\pm$ 0.3 \\
LongCLIP   & 57.0 $\pm$ 0.7 & 80.5 $\pm$ 0.6 & 87.7 $\pm$ 0.5 & 40.9 $\pm$ 0.3 & 66.3 $\pm$ 0.3 & 76.2 $\pm$ 0.3 \\
JinaCLIP   & 58.4 $\pm$ 0.7 & 81.3 $\pm$ 0.6 & 88.3 $\pm$ 0.5 & 42.9 $\pm$ 0.3 & 69.5 $\pm$ 0.3 & 78.8 $\pm$ 0.3 \\
SIGLIP2    & 67.3 $\pm$ 0.7 & 87.9 $\pm$ 0.5 & 92.9 $\pm$ 0.4 & 52.1 $\pm$ 0.3 & 75.3 $\pm$ 0.3 & 83.1 $\pm$ 0.2 \\
PE         & \textbf{75.1 $\pm$ 0.6} & \textbf{91.9 $\pm$ 0.4} & \textbf{95.2 $\pm$ 0.3} & \textbf{57.9 $\pm$ 0.3} & \textbf{80.3 $\pm$ 0.3} & \textbf{87.1 $\pm$ 0.2} \\
Kandinsky  & 43.1 $\pm$ 0.7 & 68.6 $\pm$ 0.7 & 78.6 $\pm$ 0.6 & 26.6 $\pm$ 0.3 & 49.8 $\pm$ 0.3 & 60.8 $\pm$ 0.3 \\
\bottomrule
\end{tabular}
\end{table*}

\paragraph{Probe evaluation}
We provide full results of accuracy by probe in Table \ref{tab:probe_category_results}.

\begin{table*}[h]
\centering
\small
\caption{Accuracy by probe category when the corresponding property appears in the visually close caption. Higher accuracy indicates lower sensitivity to incidental information of that category. For each model, the best-performing category is \textbf{bolded} and the worst-performing category is \underline{underlined}.}
\label{tab:probe_category_results}

\begin{tabular}{lcccccc}
\toprule
Model & Colors & Spatial & Texts & Minor & Poetic & Open Ended \\
\midrule
\model & 77.6 $\pm$ 0.3 & 75.2 $\pm$ 0.3 & \textbf{79.5 $\pm$ 0.3} & 75.2 $\pm$ 0.3 & 78.4 $\pm$ 0.2 & \underline{74.0 $\pm$ 0.3} \\
\texttt{VISTA-SBERT} & 78.2 $\pm$ 0.2 & \underline{75.5 $\pm$ 0.3} & \textbf{80.0 $\pm$ 0.3} & 77.7 $\pm$ 0.3 & 78.1 $\pm$ 0.2 & 77.9 $\pm$ 0.2 \\
\midrule
CLIP & \underline{35.7 $\pm$ 0.3} & 53.7 $\pm$ 0.3 & 46.4 $\pm$ 0.4 & 50.2 $\pm$ 0.3 & \textbf{60.6 $\pm$ 0.3} & 44.0 $\pm$ 0.3 \\
JinaCLIP & \underline{38.7 $\pm$ 0.3} & 54.3 $\pm$ 0.3 & 41.2 $\pm$ 0.3 & 52.0 $\pm$ 0.3 & \textbf{61.3 $\pm$ 0.3} & 47.9 $\pm$ 0.3 \\
LongCLIP & \underline{30.8 $\pm$ 0.3} & \textbf{54.8 $\pm$ 0.3} & 47.3 $\pm$ 0.4 & 46.8 $\pm$ 0.3 & 51.7 $\pm$ 0.3 & 45.4 $\pm$ 0.3 \\
ALIGN & \underline{40.2 $\pm$ 0.3} & 58.5 $\pm$ 0.3 & 46.2 $\pm$ 0.4 & 53.7 $\pm$ 0.3 & \textbf{61.3 $\pm$ 0.3} & 49.9 $\pm$ 0.3 \\
SIGLIP2 & \underline{43.5 $\pm$ 0.3} & 51.2 $\pm$ 0.3 & \textbf{53.0 $\pm$ 0.4} & 50.9 $\pm$ 0.3 & 46.3 $\pm$ 0.3 & 47.6 $\pm$ 0.3 \\
PE & \underline{34.9 $\pm$ 0.3} & 51.7 $\pm$ 0.3 & 42.1 $\pm$ 0.3 & 46.3 $\pm$ 0.3 & \textbf{60.0 $\pm$ 0.3} & 40.1 $\pm$ 0.3 \\
\midrule
SBERT & \underline{36.8 $\pm$ 0.3} & \textbf{50.3 $\pm$ 0.3} & 37.7 $\pm$ 0.3 & 43.4 $\pm$ 0.3 & 40.4 $\pm$ 0.3 & 46.2 $\pm$ 0.3 \\
E5 & 46.8 $\pm$ 0.3 & 49.3 $\pm$ 0.3 & \textbf{54.7 $\pm$ 0.4} & 45.8 $\pm$ 0.3 & \underline{41.8 $\pm$ 0.3} & 45.1 $\pm$ 0.3 \\
text-emb-3-large & 48.8 $\pm$ 0.3 & \textbf{54.2 $\pm$ 0.3} & 45.9 $\pm$ 0.4 & 51.3 $\pm$ 0.3 & \underline{43.8 $\pm$ 0.3} & 51.3 $\pm$ 0.3 \\
GTE-large & 48.5 $\pm$ 0.3 & \textbf{62.0 $\pm$ 0.3} & 56.8 $\pm$ 0.3 & 53.1 $\pm$ 0.3 & \underline{27.5 $\pm$ 0.3} & 54.7 $\pm$ 0.3 \\
Voyage & 39.7 $\pm$ 0.3 & \textbf{57.6 $\pm$ 0.3} & 48.7 $\pm$ 0.4 & 48.6 $\pm$ 0.3 & \underline{37.8 $\pm$ 0.3} & 52.9 $\pm$ 0.3 \\
\midrule
Kandinsky & 50.3 $\pm$ 0.3 & \textbf{55.6 $\pm$ 0.3} & \underline{41.9 $\pm$ 0.3} & 49.5 $\pm$ 0.3 & 55.3 $\pm$ 0.3 & 49.6 $\pm$ 0.3 \\
\bottomrule
\end{tabular}
\end{table*}

\subsection{User study}
\label{sec:appendix user study}

In the user study we collect human annotations through Prolific.com, recruiting 117 participants from the US and UK with approval rate $\geq 98\%$, $\geq 1000$ submissions. We compensate participants at a rate of 2.4 GBP (18 GBP per hour). In total, we collect 1185 annotations. No PII was collected beyond Prolific's basic demographics. Annotators were informed of that through the consent form, approved by our institute. In Figure \ref{fig:age prolific} we report the distribution of user's age. In terms of Gender 50\% of the uers were male, 41\% female and demographic information was unavailable for the remaining 9\%.
In Figure \ref{fig:user study flow} We show screenshots taken from the user study as shown to the users.

We additionally report in Table \ref{tab:human_disagreement_comparison} full results on head-to-head comparison between \model(\modelb) and baseline models on examples with disagreements.

\begin{table*}[t]
\centering
\small
\caption{Human-majority agreement on instances where VISTA-CLIP or VISTA-SBERT disagrees with each baseline. Correct indicates the percentage of disagreements where the corresponding VISTA model agrees with the human majority.}
\begin{tabular}{@{}rl|cc|cc@{}}
\toprule
 & \textbf{Model} & \textbf{\# Disagree} & \textbf{VISTA-CLIP Correct} & \textbf{\# Disagree} & \textbf{VISTA-SBERT Correct} \\
\midrule
\multirow{6}{*}{\rotatebox[origin=c]{90}{\scriptsize MULTIMODAL}} & CLIP & 185 & 76.2\% & 209 & 74.2\% \\
 & JinaCLIP & 171 & 71.9\% & 185 & 71.4\% \\
 & LongCLIP & 195 & 73.3\% & 207 & 72.9\% \\
 & ALIGN & 162 & 69.1\% & 188 & 67.6\% \\
 & SIGLIP2 & 189 & 73.0\% & 197 & 73.1\% \\
 & PE & 195 & 76.4\% & 219 & 74.4\% \\
\midrule
\multirow{5}{*}{\rotatebox[origin=c]{90}{\scriptsize TEXT ONLY}} & SBERT & 199 & 72.4\% & 213 & 71.8\% \\
 & E5 & 187 & 72.7\% & 207 & 71.5\% \\
 & text-emb-3-large & 167 & 68.9\% & 193 & 67.4\% \\
 & GTE-large & 188 & 70.2\% & 210 & 69.0\% \\
 & Voyage-4-nano & 163 & 77.9\% & 195 & 74.4\% \\
\midrule
 & Kandinsky & 202 & 76.2\% & 220 & 75.0\% \\
\bottomrule
\end{tabular}
\label{tab:human_disagreement_comparison}
\end{table*}

\begin{figure}[h]
    \includegraphics[width=1\linewidth]{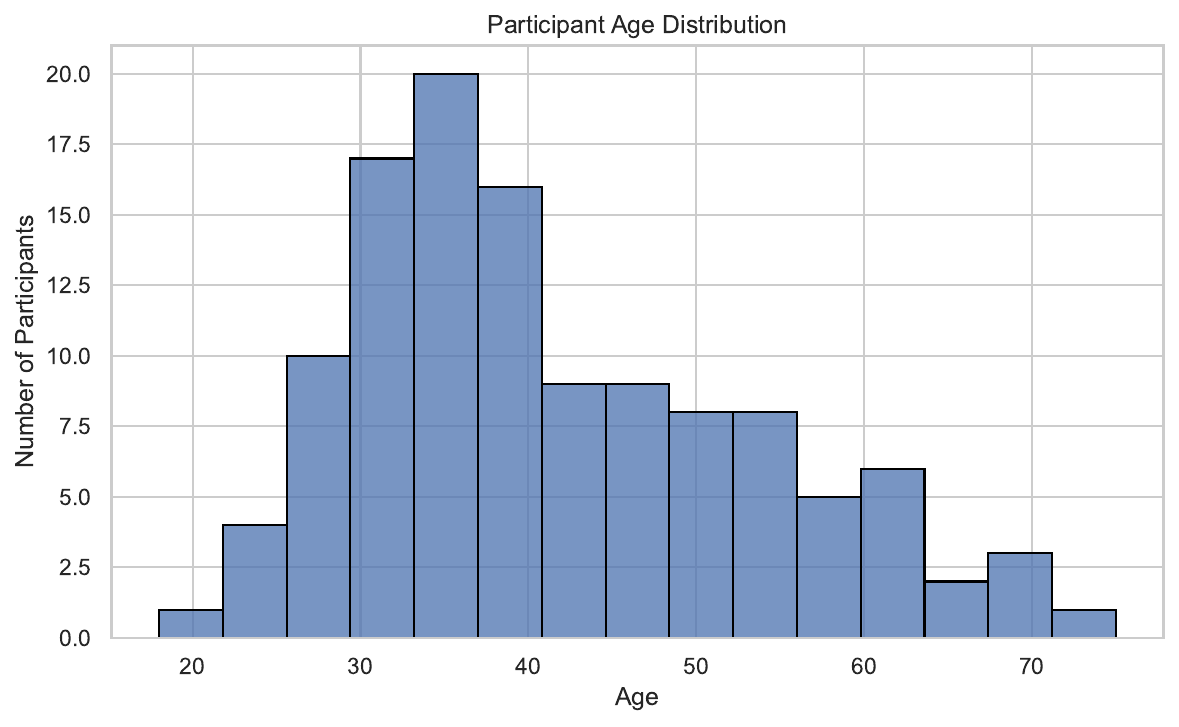}
\caption{Distribution of Prolific users by age}
   \label{fig:age prolific}
\end{figure}

\begin{figure*}[h]
    \includegraphics[width=1\textwidth]{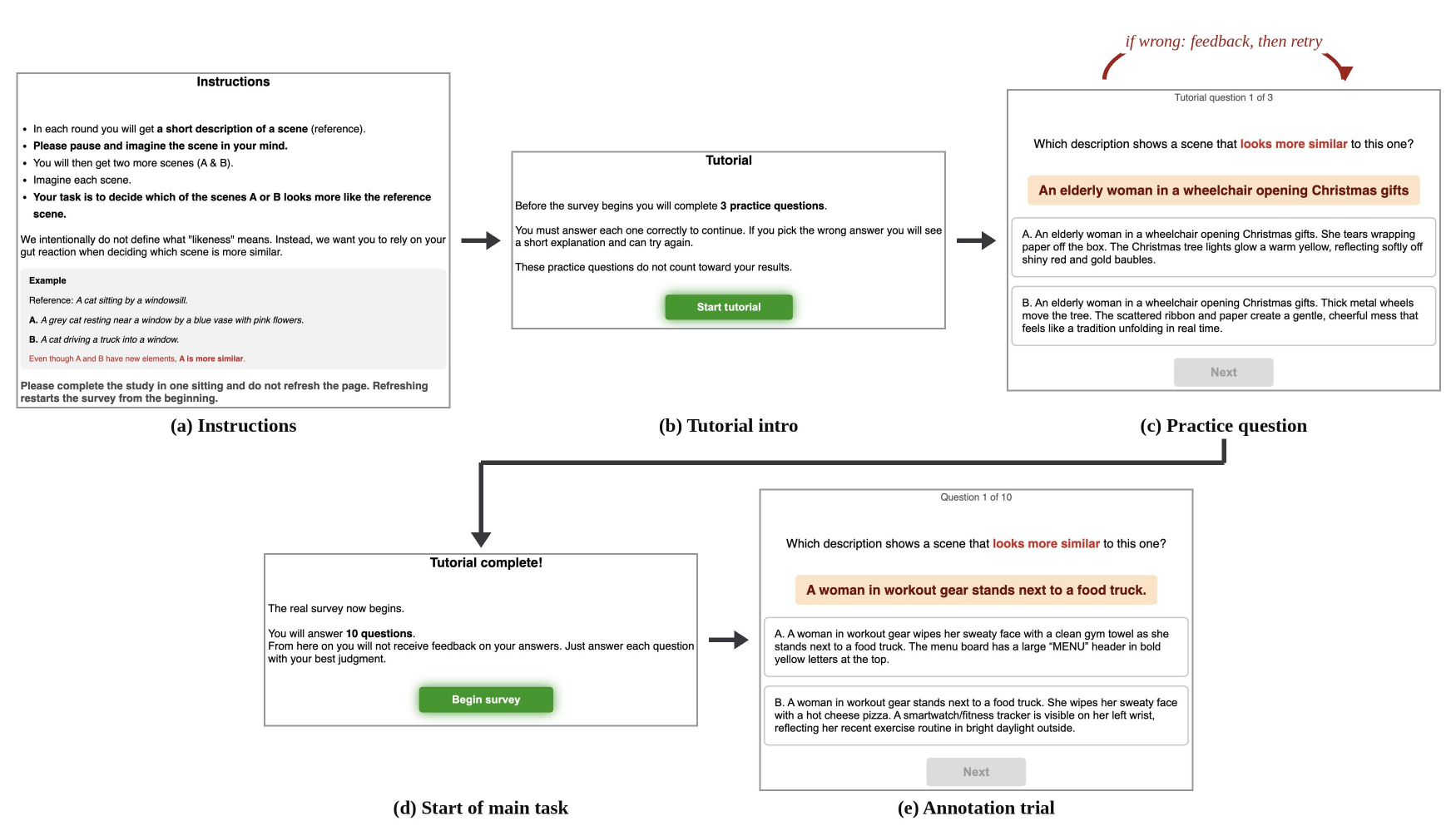}
\caption{The user study flow. (a)~Instructions with a worked example.
(b)~Tutorial introduction. (c)~One of three gated practice questions:
a wrong answer shows a short explanation and the participant must retry;
advancing requires the correct answer. (d)~Transition screen to the main
task. (e)~A main annotation trial: the participant chooses which of two
candidate descriptions looks more similar to the reference (10 trials per
participant, no feedback). The order of the two candidates is randomized
per trial.}
   \label{fig:user study flow}
\end{figure*}

\end{document}